\ifdefined\pdfminorversion\pdfminorversion=7\relax\fi
\PassOptionsToPackage{svgnames,table}{xcolor}
\documentclass[11pt,letterpaper,onecolumn]{merged_style}

\usepackage[numbers,sort&compress]{natbib}

\usepackage{cuted} 

\usepackage{booktabs}

\usepackage{currfile} 

\usepackage{caption} 

\newcommand{\method}{C-Vis}

\newcommand{\C}{\mathcal{C}}
\newcommand{\D}{\mathcal{D}}
\renewcommand{\P}{\mathcal{P}}

\definecolor{paperBlueDark}{HTML}{30556A}
\definecolor{paperBlue}{HTML}{5C8AA5}
\definecolor{paperBlueLight}{HTML}{9BC1D8}
\definecolor{paperGreenDark}{HTML}{3C583D}
\definecolor{paperGreen}{HTML}{6B8E6B}
\definecolor{paperGreenLight}{HTML}{A7C4A6}
\definecolor{paperClayDark}{HTML}{6E4335}
\definecolor{paperClay}{HTML}{AA7461}
\definecolor{paperClayLight}{HTML}{DDAE9E}

\usepackage{multirow}
\usepackage{makecell}
\usepackage{placeins}

\usepackage{cancel}
\usepackage{algorithm}
\usepackage{algpseudocode}
\usepackage{wrapfig}
\tcbuselibrary{breakable,listings}
\newcommand{\cmark}{\textcolor[rgb]{0.0, 0.55, 0.0}{\ding{51}}}
\newcommand{\xmark}{\textcolor{red}{\ding{55}}}

\newcommand{\eg}{\emph{e.g.,}}
\newcommand\blfootnote[1]{%
  \begingroup
  \renewcommand\thefootnote{}%
  \begin{NoHyper}\footnotetext{#1}\end{NoHyper}%
  \endgroup
}
\newtcolorbox{promptbox}{
  colback=black!5,
  colframe=black!75,
  boxrule=0.5pt,
  arc=1mm,
  boxsep=5pt,
}

\title{\method: Targeted Self-Evolution of Vision-Language Models via Autonomous Curriculum Synthesis}
\runningtitle{C-Vis: Targeted Self-Evolution of Vision-Language Models via Autonomous Curriculum Synthesis}

\author{\begin{minipage}{\textwidth}
  \centering
  \setlength{\parskip}{0pt}%
  {\bfseries
    Shenglang Zhang\textsuperscript{\normalfont 1,*}\quad
    Xiang Ding\textsuperscript{\normalfont 2,*}\quad
    Zhongjian Qiao\textsuperscript{\normalfont 1}\quad
    Yaoyu Chang\textsuperscript{\normalfont 1}\quad
    Junxi Huang\textsuperscript{\normalfont 3}\par
    Linghua Zhang\textsuperscript{\normalfont 1}\quad
    Lingfeng Li\textsuperscript{\normalfont 1}\quad
    Yan Huang\textsuperscript{\normalfont 4, \normalfont 5}\quad
    Shuang Qiu\textsuperscript{\normalfont 1,\textdagger}\par
  }
  \vspace{5pt}
  {\normalfont\fontsize{11}{13}\selectfont
    \textsuperscript{1}\,City University of Hong Kong\qquad
    \textsuperscript{2}\,Nagoya University\par
    \textsuperscript{3}\,University of Science and Technology of China\par
    \textsuperscript{4}\,Institute of Automation, Chinese Academy of Science\qquad
    \textsuperscript{5}\,Five Ages\par
  }
  \vspace{5pt}
  {\normalfont\small\ttfamily szhang2763-c@my.cityu.edu.hk\quad shuanqiu@cityu.edu.hk\par}
\end{minipage}}

\begin{abstract}
Self-evolution has become an effective post-training scheme for vision-language models (VLMs) due to its requirement of minimal external supervision. Current self-evolving frameworks typically rely on Proposer-Solver self-play to escalate task difficulty, yet may not reliably identify the specific topical knowledge gaps where the solver struggles, leading to training bottlenecks. To this end, we propose \method, a framework that steers VLM self-evolution via autonomous curriculum synthesis. First, a curriculum scheduler evaluates the current solver on a separate probe set. It then allocates the data generation budget across topics and difficulty levels, prioritizing weaker tasks while adjusting the difficulty distribution based on performance dynamics. Second, to scalably generate data matching the curriculum without external labels or models, a data synthesis pipeline comprising a proposer and a coder, both built on the same backbone VLM as the solver, jointly produces targeted image-QA pairs.
The proposer outlines an image and a matching question, while the coder renders the visual content via executable plotting code. Experiments across seven multimodal reasoning benchmarks show that \method~consistently outperforms strong self-evolution baselines, and achieves performance comparable to supervised reinforcement learning methods while incurring lower training costs. 
\end{abstract}

\begin{document}

\maketitle
\blfootnote{%
  \begin{tabular}[t]{@{}l@{\,}l@{}}
    \textsuperscript{*} & Equal contribution.\\
    \textsuperscript{\textdagger} & Corresponding author.
  \end{tabular}%
}
\section{Introduction}
\label{sec:intro}

Self-evolution~\cite{rzero2026, absolutezero2025}, which enables models to improve autonomously without relying on human annotations or external teacher models, has shown strong promise in Large Language Models (LLMs) post-training.
This paradigm typically adopts a co-evolving loop that initializes a proposer and a solver from a shared base model, where the proposer synthesizes questions tailored to the solver's current capability, and the solver learns from these questions using majority-vote answers as pseudo labels.

Extending this paradigm to vision-language models (VLMs)~\cite{qwen3vl2025, internvl32025} additionally requires visual inputs alongside question-answer pairs.
To meet this requirement, recent work leverages fixed image pools~\cite{visionzero2026, evolmm2025, visplay2026, ireasoner2026}, tool synthesis~\cite{mmzero2026, vico2026}, or image editing~\cite{fisa2026}.
These approaches typically use the solver's empirical accuracy $\hat{a}$ to filter out overly easy or hard questions and reward uncertainty (\eg~$\text{min}(\hat{a}, 1-\hat{a})$) to escalate task difficulty.
However, such scalar feedback only indicates ``\emph{how well the solver learns}'' instead of ``\emph{what the solver should learn}'' in a fine-grained manner, failing to identify the exact topical knowledge gaps where the solver struggles and leading to training bottlenecks as the solver improves.

\begin{wrapfigure}{r}{0.5\textwidth} 
  \centering
  \includegraphics[width=\linewidth]{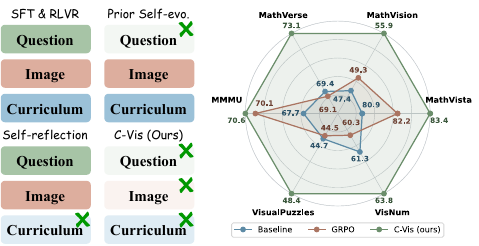}
  \caption{\method~consistently improves baseline (right) without any training labels and manual curriculum (left).}
  \label{fig:fig1}
\end{wrapfigure}

To overcome this limitation, prior efforts leverage self-reflection~\cite{r3v2025, sherlock2025} to critique reasoning traces and revise erroneous outputs. 
Yet they primarily focus on correcting individual responses on existing samples rather than synthesizing new questions. 
To diagnose broader weaknesses, recent work~\cite{dpe2026, fisa2026} builds agentic pipelines to summarize the solver's error patterns, and accordingly generate targeted labels or edit images.
As such, this strategy heavily relies on stronger LLMs~\cite{gpt52026, gemini32026} to analyze failure modes or image generation models~\cite{zimage2025, qwenimage2025} to edit seed images, which limits its applicability to closed-loop self-evolution (Figure~\ref{fig:fig1} left).

We propose \method, a self-evolution framework that steers training via autonomous curriculum synthesis. 
At the beginning of each evolution round, we evaluate the solver on a lightweight validation probe across diverse topics and difficulties.
Based on the solver's performance dynamics, a \textbf{curriculum scheduler} allocates data generation budgets at two levels: 
i) topic-level, which increases ratios for weaker topics, and 
ii) difficulty-level, which shifts weight toward harder samples as the solver's proficiency improves, and vice versa.
To scalably generate data matching these curriculum budgets, our \textbf{data synthesis pipeline} moves beyond prior self-evolution paradigms that rely on seed images, synthesizing samples from scratch without external visual or textual seeds~\cite{mmzero2026}.
The pipeline coordinates two specialized agents initialized from the same backbone as the solver: a \textit{proposer} generates plan-question-answer triplets conditioned on the assigned topic and difficulty, where each plan specifies the required visual layout; a \textit{coder} then iteratively writes, executes, and refines Python scripts in a ReAct loop~\cite{react2023} to render the corresponding images.
Together, curriculum scheduling and programmatic synthesis form a fully autonomous closed loop, eliminating the need for external training data or manual curriculum tuning.

We evaluate \method~with two VLM backbones, Qwen3.5-9B~\cite{qwen352026} and Qwen3-VL-8B-Instruct~\cite{qwen3vl2025}, across seven multimodal reasoning benchmarks. 
Experiments show that \method~consistently improves the baseline (Figure~\ref{fig:fig1} right) by 3.6 and 3.5 percentage points on Qwen3.5-9B and Qwen3-VL-8B-Instruct respectively, and surpasses several strong self-evolution baselines. 
\method~also achieves comparable performance to supervised reinforcement learning (RL) methods while incurring lower training costs.
Further analysis demonstrates that adaptive curriculum scheduling is critical for maintaining steady performance gains across evolution rounds. 
In summary, our major contributions are threefold:
\begin{itemize}[itemsep=6pt]
  \item We propose \method, a fully autonomous VLM self-evolution framework that highlights curriculum-guided training and a seed-free data synthesis pipeline.
  \item We introduce a two-level curriculum scheduler that allocates topic- and difficulty-level generation budgets based on the solver's cross-round performance dynamics.
  \item We demonstrate strong empirical performance and superior training efficiency across seven multimodal reasoning benchmarks and two VLM backbones.
\end{itemize}


\section{Related work}
\label{sec:related}

\noindent\textbf{Post-training for VLMs.}
Post-training enhances the multimodal reasoning capabilities of VLMs through supervised fine-tuning (SFT) and RL. 
Early efforts~\cite{llava2023} rely on large-scale visual instruction tuning to build basic visual perception and cross-modal alignment. 
With the rise of long chain-of-thought (CoT) reasoning in LLMs~\cite{deepseekmath2024,deepseekr12025, gpto12024}, reinforcement learning with verifiable rewards (RLVR) has attracted growing interest in VLMs~\cite{visionr12026,vlrethinker2025,mmeureka2025}. 
Unlike SFT, which requires costly reasoning traces, RLVR only relies on verifiable final answers, making it cost-effective and easy to scale. 
Subsequent studies have integrated RLVR with tool use~\cite{deepeyesv22026}, teacher distillation~\cite{openmmreasoner2026}, self-rewarding~\cite{visionsr12026}, and on-policy self-distillation (OPSD)~\cite{visionopd2026}. However, these approaches fundamentally depend on human-curated datasets or supervision from stronger models, bounding their performance and scalability within the scope of external guidance.

\begin{wraptable}{r}{0.5\textwidth}
\vspace{-10pt}
\caption{Comparison between our method and existing approaches.
TF (Text-Free), IF (Image-Free), and MF (Model-Free)
denote training without text annotations, without raw images, and without an
external model during evolution, respectively.}
\label{tab:comp}
\centering
\footnotesize
\setlength{\tabcolsep}{2.5pt}
\begin{tabularx}{\linewidth}{>{\raggedright\arraybackslash}X c c c c}
\toprule
\textbf{Method} & \textbf{TF} & \textbf{IF} & \textbf{MF} & \textbf{Techniques} \\
\midrule
\multicolumn{5}{l}{\textit{Supervised post-training methods}} \\
\midrule
Math-LLaVA~\cite{mathllava2024} & \xmark & \xmark & \xmark & SFT \\
Vision-R1~\cite{visionr12026} & \xmark & \xmark & \cmark & RLVR \\
Vision-SR1~\cite{visionsr12026} & \xmark & \xmark & \cmark & Self-reward \\
DeepEyes~\cite{deepeyes2026,deepeyesv22026} & \xmark & \xmark & \cmark & Agentic tool use \\
Vision-OPD~\cite{visionopd2026} & \xmark & \xmark & \cmark & OPSD \\
\midrule
\multicolumn{5}{l}{\textit{Self-evolution methods}} \\
\midrule
VisionZero~\cite{visionzero2026} & \cmark & \xmark & \cmark & Self-play \\
VisPlay~\cite{visplay2026} & \cmark & \xmark & \cmark & Self-play \\
DPE~\cite{dpe2026} & \cmark & \xmark & \xmark & Failure diagnostic \\
MM-Zero~\cite{mmzero2026} & \cmark & \cmark & \cmark & Tri-role interactions \\
VICO~\cite{vico2026} & \cmark & \xmark & \cmark & Image-edit \\
\rowcolor[HTML]{CEE1EA}
\method~(ours) & \cmark & \cmark & \cmark & Adaptive curriculum \\
\bottomrule
\end{tabularx}
\vspace{-10pt}
\end{wraptable}
\noindent\textbf{Self-evolving VLMs.}
Self-evolving frameworks~\cite{absolutezero2025,rzero2026} have improved LLMs with minimal training data.
Recent efforts extend this paradigm to multimodal reasoning. VisionZero~\cite{visionzero2026} and VisPlay~\cite{visplay2026} promote challenging visual questions grounded on raw image input, while MM-Zero~\cite{mmzero2026} introduces a Proposer–Coder–Solver framework that synthesizes visual tasks from scratch.
However, existing methods either rely on solver's current performance to filter tasks without pinpointing specific weaknesses, or depend on external models for error diagnosis~\cite{dpe2026}. 
\method~instead interleaves validation probing with training to track the solver's performance dynamics, steering data synthesis directly toward its topic- and difficulty-level bottlenecks.
We compare \method~with representative approaches in Table~\ref{tab:comp}.

\noindent\textbf{Adaptive curriculum learning.}
Curriculum learning~\cite{cl2009,clsurvey2022} improves training effectiveness and convergence by organizing training samples in a meaningful order, typically from easy to hard.
In VLM post-training, this strategy is widely used to structure multi-stage reinforcement learning by progressively increasing task difficulty~\cite{vlcogito2025,currreft2025,glmv2025,puzzlecraft2025}.
Yet these approaches rely on rigid, predefined task sequences and manual stage transitions. 
To improve flexibility, adaptive curriculum methods~\cite{acl2021,adarft2026} dynamically adjust the training distribution based on the model's ongoing performance, but they remain restricted to resampling or filtering existing static datasets.
\method~instead couples adaptive curriculum scheduling with zero-data synthesis, dynamically adjusting topic and difficulty budgets based on cross-round validation performance to transcend both fixed progressions and static data pools.

\section{Methodology}
\label{sec:method}
\begin{figure*}[!t]
  \centering
  \includegraphics[width=\textwidth]{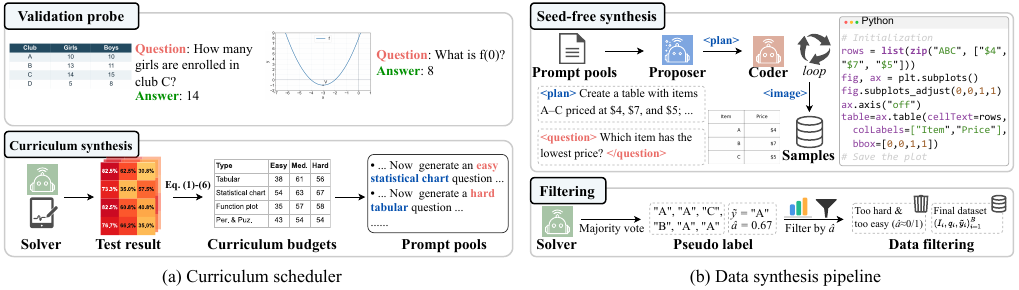}
  \caption{Overview of \method. (a) The curriculum scheduler allocates generation budgets from validation results. (b) The data synthesis pipeline creates and filters visual reasoning tasks, to reach the budgets.}
  \label{fig:method}
\end{figure*}

In this section, we introduce \method, a self-evolution framework that steers VLM post-training through autonomous curriculum synthesis. 
\method~coordinates three agent roles derived from a shared base model: a \textit{proposer}, a \textit{coder}, and a \textit{solver}.
As illustrated in Figure~\ref{fig:method}, the training workflow runs in a closed, autonomous loop composed of two primary modules:
a \textbf{curriculum scheduler} and a \textbf{data synthesis pipeline}.

At each evolution round, the curriculum scheduler first profiles the solver on a validation probe and allocates generation budgets across topics and difficulty levels (Section~\ref{sec:method_curriculum}).
Conditioned on these budgets, the synthesis module generates multimodal reasoning tasks from scratch and filters them (Section~\ref{sec:method_data}).
The solver is then optimized on the retained samples (Section~\ref{sec:method_opt}).
This entire training loop is self-contained, requiring neither human intervention nor assistance from external models.


\subsection{Autonomous Curriculum Synthesis}
\label{sec:method_curriculum}
\begin{wraptable}{r}{0.55\textwidth} 
  \vspace{-30pt} 
  \centering
  \footnotesize 
  \renewcommand{\arraystretch}{1.15}
  \caption{Topics in the validation set and synthetic data.}
  \label{tab:topic}
  \begin{tabular}{ll}
    \toprule
    \textbf{Topic} & \textbf{Task} \\
    \midrule
    Tabular & Reason over values and relations in tables. \\
    Statistical chart & Interpret patterns and relationships in charts. \\
    Function plot & Answer math questions of function curves. \\
    Perception \& puzzles & Reason about objects and spatial constraints. \\
    \bottomrule
  \end{tabular}
  \vspace{-10pt} 
\end{wraptable}

Given a target training dataset size $B$ for each round, the curriculum scheduler distributes the generation budget across visual reasoning topics and difficulty levels. An ideal curriculum should target the solver's weaknesses and dynamically adjust task difficulty as the solver improves or regresses.

To diagnose what the solver struggles with, we first construct a fixed \textit{validation probe} $D_\text{V}$ offline using GPT-6 Sol~\cite{gpt6luna2026}. It contains $N=240$ multimodal reasoning QAs balanced across a topic set $\C$ as described in Table~\ref{tab:topic} and a three-level difficulty set $\D = \{\text{easy, medium, hard}\}$. At round $t$, we evaluate the solver on $D_\text{V}$ using Avg@8 to obtain the 
accuracy $a_{c,d}^t$ for topic $c \in \mathcal{C}$ at difficulty $d\in \mathcal{D}$, and the overall topic accuracy $a_c^t$. We omit $t$ when clear from context.

\noindent\textbf{Allocate across topics.}
To assign more budget to weaker topics while maintaining basic coverage across all topics, we define the topic distribution as:
\begin{equation}
  \label{eq:cat}
  p(c)=\frac{\epsilon}{\left| \C \right|}+(1-\epsilon)\frac{1-a_c}{\sum_{i\in \C}1-a_i},
\end{equation}
where $\epsilon$ balances weakness targeting and uniform exploration.

\noindent\textbf{Allocate across difficulties.}
Unlike topic allocation, which directly uses the error rate $1-a_c$ to assign more budget to weaker topics, applying the same rule to difficulty levels $d$ would always favor the hardest level. Within a topic $c$, difficulty levels that are far beyond the solver's reach ($a_{c,d} \to 0$) or already mastered ($a_{c,d} \to 1$) provide little learning signal during reinforcement learning. 
Therefore, we measure the learning value of each difficulty level $d$ using an uncertainty weight:
\begin{equation*}
  w(d|c) = a_{c,d}(1 - a_{c,d}).
\end{equation*}
Intuitively, $w(d|c)$ reaches its maximum at intermediate accuracy ($a_{c,d}=0.5$), guiding the budget toward the difficulty level that best matches the solver's current capability boundary. Normalizing $w(d|c)$ yields the base difficulty distribution:
\begin{equation}
  \label{eq:diff_1}
  p(d|c)=\frac{w(d|c)}{\sum_{j\in \D} w(j|c)}.
\end{equation}

\noindent\textbf{Dynamic adjustment.}
Static uncertainty alone only reflects ``\emph{how well the model learns}'' in a single round, failing to capture ``\emph{what the model should learn}'' from cross-round progress. For example, if accuracies across $\D$ shift from $(0.5, 0.5, 0.5)$ to $(0.6, 0.6, 0.6)$, Eq.~\ref{eq:diff_1} yields the same $(1/3, 1/3, 1/3)$ distribution, ignoring that the solver has improved and needs harder samples. We therefore introduce a dynamic adjustment strategy based on historical performance. Specifically, using the topic accuracy change between consecutive rounds:
\begin{equation*}
  \Delta a_c^t =\begin{cases}
  0,&t=1,\\a_c^t - a_c^{t-1},&t>1,
  \end{cases} 
\end{equation*}
and direction scores $l_{\text{easy}} < l_{\text{medium}} < l_{\text{hard}}$ (set to $-5, 0, 5$ by default), we tilt the difficulty distribution as:
\begin{equation}
  \label{eq:diff_2}
  \tilde{p}(d|c)=\frac{p(d|c) \exp(l_d\Delta a_c^t)}{\sum_{j\in \D} p(j|c) \exp(l_j\Delta a_c^t)}.
\end{equation}
When the solver improves ($\Delta a_c^t > 0$), Eq.~\ref{eq:diff_2} shifts more weight toward harder questions, and vice versa.

\noindent\textbf{Curriculum budgets.}
Multiplying the topic and adjusted difficulty probabilities gives the joint distribution:
\begin{equation*}
  p(c,d)=p(c)\tilde{p}(d|c).
\end{equation*}
We compute integer budgets $n_{c,d}$ from $p(c,d)\cdot B$ via the Largest Remainder Method~\cite{balinski1982fair} so that $\sum_{c,d} n_{c,d} = B$. To convert these numerical budgets into textual inputs for data synthesis, we fill a predefined instruction template with each pair $(c, d)$ and repeat it $n_{c,d}$ times, forming a prompt pool $\P$ of $B$ task requests. With this scheduler, the solver practices weak topics at suitable difficulties and adapts to harder tasks as it improves. 

\subsection{Training Data Generation}
\label{sec:method_data}

Most self-evolution frameworks rely on raw seed images and only generate questions, limiting diversity and scalability. Inspired by MM-Zero~\cite{mmzero2026}, we adopt a seed-free synthesis pipeline where a \textit{proposer} generates visual plans and QA pairs, while a \textit{coder} renders the images.

\noindent\textbf{Proposer.}
The curriculum budgets $\{n_{c,d}\}$ form a prompt pool $\P$. Given a topic-difficulty prompt $x_{c,d}\sim \P$, the proposer generates a triplet from text alone:
\begin{equation*}
    (p, q, y) \sim \pi_P(\cdot | x_{c,d}),
\end{equation*}
where $p$, $q$, and $y$ denote the visual rendering plan, question, and auxiliary answer, respectively. We select topics in $\C$ because they feature both multi-step visual reasoning and structured layouts suitable for programmatic rendering. To equip the base VLM (\eg~Qwen3.5-9B) with the ability to format visual plans and construct training labels across topics and difficulties, we follow VICO~\cite{vico2026}, using GPT-6 Sol to generate warm-start instructions and fine-tune the base VLM on them to serve as our proposer.

\noindent\textbf{Coder.}
The coder receives the plan $p$ and renders an image $I$ via a ReAct~\cite{react2023} code-execution loop, while the question $q$ and answer $y$ are withheld to avoid leaking the solution into the image. Guided by topic-specific code templates that provide basic layout rules, it writes and runs Python scripts in a sandbox. If execution fails or produces an invalid image, the coder uses the error message to debug the script and regenerate. We use the unadapted base VLM as the coder without fine-tuning, as modern small VLMs already exhibit strong coding capabilities.

\noindent\textbf{Data filtering.}
A filtering mechanism then evaluates the generated candidates using the current solver. For each candidate $(I,q)$, the solver samples $m$ responses to obtain a majority-vote pseudo-label $\tilde{y}$ and empirical accuracy $\hat{a}$. 
We then discard samples with $\left|\hat{a}-0.5\right|>\Delta$, where $\Delta\in[0,0.5)$ is a pre-defined threshold. These samples are either too difficult ($\hat{a} < 0.5-\Delta$) or overly trivial ($\hat{a} > 0.5+\Delta$) for the current solver, offering negligible learning utility for policy optimization in GRPO-based RL~\cite{rzero2026}. We repeat the generation-filtering loop until reaching the target budgets.
\subsection{Overall Optimization}
\label{sec:method_opt}


With the curated training set $D_\text{T} = \{(I_i, q_i, \tilde{y}_i)\}_{i=1}^B$, we update the solver via GRPO~\cite{deepseekmath2024} using a binary reward. For a sampled response with extracted answer $\hat{y}_i$, the reward is defined as:
\begin{equation*}
    r(\hat{y}_i, \tilde{y}_i) = \begin{cases}
        1, & \text{if } \hat{y}_i \text{ matches } \tilde{y}_i, \\
        0, & \text{otherwise.}
    \end{cases}
\end{equation*}
Across evolution rounds, this loop progressively strengthens the solver's reasoning capability. Notably, we keep both the proposer and coder frozen throughout training; since the curriculum scheduler and online filtering already adapt the task distribution, freezing them stabilizes synthesis and reduces training cost.

\section{Experiments}
\label{sec:experiment}
\begin{table*}[!t]
 \caption{Competing with SOTA VLMs across seven multimodal reasoning benchmarks. We use \textbf{bold} and \underline{underline} for the best and second-best results among non-API-based models, respectively.}
\centering
\scriptsize
\begin{tabular}{l|ccc|c|cccc|c}
\toprule
\multirow{2}{*}{\textbf{Method}} & 
\multicolumn{4}{c|}{\textbf{Mathematical reasoning}} & 
\multicolumn{4}{c|}{\textbf{General visual reasoning}} &
\multirow{2}{*}{\textbf{Avg.}}\\
\cmidrule(lr){2-5} \cmidrule(lr){6-9}
& 
\textbf{MathVision} & \textbf{MathVista} & \textbf{MathVerse} & \textbf{Avg.} & 
\textbf{MMMU} & \textbf{MMStar} & 
\textbf{VisualPuzzles} & \textbf{VisNum} \\
\midrule
\multicolumn{10}{l}{\textit{API-based models}}\\
\midrule
Gemini 3.8-flash~\cite{gemini38flash2026} & 93.8 & 92.0 & 86.8 & 90.9 & 88.8 & 85.7 & 80.7 & 90.4 & 88.3 \\
GPT-6 Sol~\cite{gpt6luna2026} & 65.8 & 78.2 & 78.7 & 74.2 & 74.9 & 74.3 & 61.6 & 72.1 & 72.2 \\
Deepseek-v4.1-Flash~\cite{deepseekv41flash2026} & 49.3 & 80.3 & 70.7 & 66.8 & 76.3 & 74.7 & 48.7 & 64.4 & 66.4 \\
\midrule
\multicolumn{10}{l}{\textit{Open-source VLMs}}\\
\midrule
Qwen2.5-VL-7B~\cite{qwen25vl2025} & 23.0 & 70.3 & 44.3 & 45.9 & 54.3 & 61.9 & 32.8 & 49.4 & 48.0 \\
Qwen3-VL-8B-Instruct~\cite{qwen3vl2025} & 30.9 & 75.8 & 57.3 & 54.7 & 61.3 & 70.5 & 39.8 & 51.0 & 55.2 \\ 
Qwen3.5-9B~\cite{qwen352026} & 47.4 & 80.9 & \underline{69.4} & 65.9 & 67.7 & 74.7 & 44.7 & 61.3 & 63.7 \\
InternVL3-8B~\cite{internvl32025} & 23.4 & 66.4 & 45.3 & 45.0 & 56.2 & 65.7 & 32.4 & 46.7 & 48.0 \\
InternVL3.5-8B~\cite{internvl352025} & 31.6 & 73.7 & 45.6 & 50.3 & 57.8 & 66.4 & 39.9 & 47.0 & 51.7 \\
Molmo2-8B~\cite{molmo22026} & 18.4 & 61.0 & 32.7 & 37.4 & 53.2 & 60.9 & 29.7 & 39.8 & 42.2 \\
MiniCPM-v 4.5-9B~\cite{minicpmv452026} & 29.3 & 74.0 & 52.4 & 51.9 & 57.7 & 66.5 & 37.2 & 45.2 & 51.8 \\
\midrule
\multicolumn{10}{l}{\textit{RL-based post-trained reasoning VLMs}}\\
\midrule
Vision-R1~\cite{visionr12026} & 40.8 & 73.5 & 52.4 & 55.6 & 51.3 & 64.5 & 32.0 & 47.4 & 51.7 \\
MM-Eureka-Qwen-7B~\cite{mmeureka2025} & 26.9 & 73.0 & 50.3 & 50.1 & 54.3 & 63.5 & 32.9 & 51.1 & 50.3 \\
VL-Rethinker~\cite{vlrethinker2025} & 32.3 & 74.9 & 54.2 & 53.8 & 56.7 & 64.7 & 35.7 & 49.7 & 52.6 \\
Vision-SR1~\cite{visionsr12026} & 28.0 & 69.5 & 46.8 & 48.1 & 57.1 & 62.3 & 32.5 & 41.5 & 48.2 \\
DeepEyesV2~\cite{deepeyesv22026} & 28.9 & 71.9 & 52.7 & 51.2 & 52.0 & 61.3 & 27.8 & 45.9 & 48.6 \\
PEARL-Qwen3-8B~\cite{pearl2026} & 41.4 & 80.1 & 63.7 & 61.7 & 64.8 & 73.1 & 42.6 & 58.0 & 60.5 \\
Vision-OPD-9B~\cite{visionopd2026} & 48.0 & \underline{82.4} & 68.7 & 66.4 & 66.8 & 73.3 & \underline{45.9} & 57.4  & 63.2 \\
Vero-Qwen35-9B~\cite{vero2026} & 44.7 & 81.6 & 67.4 & 64.6 & 65.6 & \underline{75.4} & 35.3 & \textbf{71.5} & 63.1 \\
Qwen3-VL-8B \textit{w}/ GRPO & 33.6 & 76.0 & 57.5 & 55.7 & 61.7 & 70.3 & 37.6 & 51.7 & 55.5 \\
Qwen3.5-9B \textit{w}/ GRPO & \underline{49.3} & 82.2 & 69.1 & \underline{66.9} & \underline{70.1} & 75.2 & 44.5 & 60.3 & \underline{64.4} \\
\midrule
\multicolumn{10}{l}{\textit{Iterative-evolution VLMs}}\\
\midrule
VisionZero (CLEVR)~\cite{visionzero2026} & 28.4 & 72.2 & 53.2 & 51.3 & 58.8 & 65.2 & 33.3 & 46.9 & 51.1 \\
VisPlay~\cite{visplay2026} & 31.6 & -- & 39.1 & -- & 38.3 & -- & -- & 32.6 & --\\
EvoLMM~\cite{evolmm2025} & 24.8 & 70.5 & 44.9 & 46.7 & 52.0 & 62.1 & 30.6 & 49.8 & 47.8 \\
iReasoner~\cite{ireasoner2026} & 25.3 & 69.7 & 45.9 & 47.0 & 52.4 & -- & -- & -- & --\\
DPE~\cite{dpe2026} &  34.9 & 75.7 & 59.0& 56.5 & 62.4 & 71.2 & 41.1 & 52.4 & 56.7 \\
MM-Zero~\cite{mmzero2026} & 35.2 & 76.7 & 56.8 & 56.2 & 59.6 & 71.2 & 42.7 & 55.9 & 56.9 \\
RISE~\cite{rise2026} &  36.1 & 68.7 & 49.1 & 51.3 & 59.6  & --& -- & -- & --\\
VICO~\cite{vico2026} & 39.4 & 78.4 & 55.0 & 57.6 & 65.2 & -- & -- & -- & --\\ 


\rowcolor{paperBlueLight!50}[\tabcolsep][\dimexpr\tabcolsep+0.2pt\relax]
\method~(Qwen3-VL-8B)      & 41.1 & 77.3 & 59.4 & 59.3 & 61.6 & 70.9 & 41.7 & 59.0 & 58.7 \\
\noalign{\kern-0.2pt}
\rowcolor{paperBlueLight!20}[\tabcolsep][\dimexpr\tabcolsep+0.2pt\relax]
\quad$\Delta$ (\textit{vs} Base model)     & +10.2 & +1.5 & +2.1 & +4.6 & +0.3 & +0.4 & +1.9 & +8.0 & +3.5 \\
\noalign{\kern-0.2pt}
\rowcolor{paperBlueLight!20}[\tabcolsep][\dimexpr\tabcolsep+0.2pt\relax]
\quad$\Delta$ (\textit{vs} GRPO)     & +7.5 & +1.3 & +1.9 & +3.6 & -0.1 & +0.6 & +4.1 & +7.3 & +3.2 \\
\noalign{\kern-0.2pt}
\rowcolor{paperClayLight!50}[\tabcolsep][\dimexpr\tabcolsep+0.2pt\relax]
\method~(Qwen3.5-9B)      & \textbf{55.9} & \textbf{83.4} & \textbf{73.1} & \textbf{70.8} & \textbf{70.6} & \textbf{75.9} & \textbf{48.4} & \underline{63.8} & \textbf{67.3} \\
\noalign{\kern-0.2pt}
\rowcolor{paperClayLight!20}[\tabcolsep][\dimexpr\tabcolsep+0.2pt\relax]
\quad$\Delta$ (\textit{vs} Base model)     & +8.5 & +2.5 & +3.7 & +4.9 & +2.9 & +1.2 & +3.7 & +2.5 & +3.6 \\
\noalign{\kern-0.2pt}
\rowcolor{paperClayLight!20}[\tabcolsep][\dimexpr\tabcolsep+0.2pt\relax]
\quad$\Delta$ (\textit{vs} GRPO)     & +6.6 & +1.2 & +4.0 & +3.9 & +0.5 & +0.7 & +3.9 & +3.5 & +2.9 \\
\bottomrule
\end{tabular}
\label{tab:sota}
\end{table*}

\subsection{Experimental setup}

\noindent\textbf{Training.} 
We use Qwen3.5-9B~\cite{qwen352026} and Qwen3-VL-8B-Instruct~\cite{qwen3vl2025} as backbones. We run \method~for $T=4$ rounds by default, collecting $B=640$ training samples per round. In each round, we use GRPO~\cite{deepseekmath2024} to train the solver with a learning rate of $1\times10^{-6}$ and a rollout size of $G=8$. For data generation, we set the exploration factor $\epsilon=0.2$ and sample $m=10$ solver responses for majority voting, with the filtering threshold $\Delta=0.3$. All experiments are conducted on $8\times$ H20 GPUs with ms-swift~\cite{msswift2025}.

\begin{table*}[!t]
\caption{Comparison of post-training and self-evolution methods on Qwen3-VL-8B-Instruct. \# Seed labels: the number of external annotated QAs used during evolution (240 in \method~refers to the offline validation probe $D_\text{V}$). \textbf{Bold} and \underline{underlined} values mark the best and second-best self-evolution results. \textsuperscript{\dag} indicates methods requiring external supervision \textit{during post-training or evolution}.}
\centering
\footnotesize
\setlength{\tabcolsep}{3.6pt}
\begin{tabular}{l c|ccc|c|cccc|c}
\toprule
\multirow{2}{*}{\textbf{Method}} &
\multirow{2}{*}{\makecell{\textbf{\# Seed}\\\textbf{labels}}} &
\multicolumn{4}{c|}{\textbf{Mathematical reasoning}} &
\multicolumn{4}{c|}{\textbf{General visual reasoning}} &
\multirow{2}{*}{\textbf{Avg.}}\\
\cmidrule(lr){3-6} \cmidrule(lr){7-10}
& &
\textbf{MathVision} & \textbf{MathVista} & \textbf{MathVerse} &
\textbf{Avg.} &
\textbf{MMMU} & \textbf{MMStar} &
\textbf{VisualPuzzles} & \textbf{VisNum} \\
\midrule
Qwen3-VL~\cite{qwen3vl2025}
& -- & 30.9 & 75.8 & 57.3 & 54.7
& 61.3 & 70.5 & 39.8 & 51.0 & 55.2 \\
\quad \textit{w}/ GRPO\textsuperscript{\dag}~\cite{deepseekmath2024}
& 4k & 33.6 & 76.0 & 57.5 & 55.7
& 61.7 & 70.3 & 37.6 & 51.7 & 55.5 \\
PEARL\textsuperscript{\dag}~\cite{pearl2026}
& ${\sim}$39k & 41.4 & 80.1 & 63.7 & 61.7
& 64.8 & 73.1 & 42.6 & 58.0 & 60.5 \\
\midrule
DPE\textsuperscript{\dag}~\cite{dpe2026}
& 1k & 34.9 & 75.7 & \underline{59.0} & 56.5
& \underline{62.4} & \textbf{71.2} & 41.1 & 52.4 & 56.7 \\
MM-Zero~\cite{mmzero2026}
& 0 & 35.2 & 76.7 & 56.8 & 56.2
& 59.6 & \textbf{71.2} & \textbf{42.7} & \underline{55.9} & \underline{56.9} \\
RISE~\cite{rise2026}
& 0 & 36.1 & 68.7 & 49.1 & 51.3
& 59.6 & -- & -- & -- & -- \\
VICO~\cite{vico2026}
& 2k & \underline{39.4} & \textbf{78.4} & 55.0 & \underline{57.6}
& \textbf{65.2} & -- & -- & -- & -- \\
\rowcolor{paperBlueLight!50}[\tabcolsep][\dimexpr\tabcolsep+0.2pt\relax]
\method
& 240 & \textbf{41.1} & \underline{77.3} & \textbf{59.4} & \textbf{59.3}
& 61.6 & \underline{70.9} & \underline{41.7} & \textbf{59.0} & \textbf{58.7} \\
\bottomrule
\end{tabular}
\label{tab:main_results}
\end{table*}
\noindent\textbf{Baselines.}
We compare against three groups of baselines: 
\textbf{(i)} open-source base models, including Qwen series~\cite{qwen25vl2025,qwen3vl2025,qwen352026,qwen382026}, InternVL series~\cite{internvl32025,internvl352025}, Molmo2-8B~\cite{molmo22026}, and MiniCPM-v 4.5~\cite{minicpmv452026}; 
\textbf{(ii)} supervised RL-based VLMs, including Vision-R1-7B~\cite{visionr12026}, MM-Eureka-Qwen-7B~\cite{mmeureka2025}, VL-Rethinker-7B~\cite{vlrethinker2025}, Vision-SR1-7B~\cite{visionsr12026}, DeepEyesV2~\cite{deepeyesv22026}, PEARL~\cite{pearl2026}, Vision-OPD~\cite{visionopd2026}, Vero-Qwen35-9B~\cite{vero2026}, and a simple GRPO baseline fine-tuned on a 4k subset of Vision-SR1-47K; 
\textbf{(iii)} self-evolution frameworks, including VisionZero~\cite{visionzero2026}, VisPlay~\cite{visplay2026}, EvoLMM~\cite{evolmm2025}, iReasoner~\cite{ireasoner2026}, DPE~\cite{dpe2026}, MM-Zero~\cite{mmzero2026}, RISE~\cite{rise2026}, and VICO~\cite{vico2026}.
For reference, we additionally test three frontier API-based models: Gemini 3.8-flash~\cite{gemini38flash2026}, GPT-6 Sol~\cite{gpt6luna2026}, and DeepSeek-v4.1-Flash~\cite{deepseekv41flash2026}.

\noindent\textbf{Benchmarks.}
We evaluate \method~on seven benchmarks spanning mathematical reasoning (MathVision~\cite{mathvision2024}, MathVista~\cite{mathvista2024}, and MathVerse~\cite{mathverse2024}) and general visual reasoning (MMMU~\cite{mmmu2024}, MMStar~\cite{mmstar2024}, VisNumBench~\cite{visnumbench2025}, and VisualPuzzles~\cite{visualpuzzles2026}). We follow a cross-dataset zero-shot evaluation setting with identical sampling parameters (maximum response length 4096 tokens, temperature 0.7, top-$p$ 0.95, and top-$k$ 20). Full implementation details are in the Supplementary Material.

\subsection{Main Results}
\noindent\textbf{Comparison with state-of-the-art VLMs.}
Table~\ref{tab:sota} compares \method~with leading open-source and post-trained VLMs. 
Applied across Qwen3-VL-8B-Instruct and Qwen3.5-9B, \method~yields average gains of +3.5\% and +3.6\% over their respective base models, reaching overall accuracies of 58.7 and 67.3.
On mathematical reasoning tasks, \method~boosts MathVision accuracy by +10.2\% on Qwen3-VL-8B and +8.5\% on Qwen3.5-9B, lifting the overall mathematical average by +4.6\% and +4.9\%.
Similarly, on general visual reasoning benchmarks, \method~improves Qwen3-VL-8B by +8.0\% on VisNumBench. %
Compared to standard fixed-data reinforcement learning (\textit{w/ GRPO}), \method~achieves +3.2\% and +2.9\% higher average accuracy on the two backbones, and surpasses RL models Vero~\cite{vero2026} and Vision-OPD~\cite{visionopd2026} (both derived from Qwen3.5-9B) by about +4\% overall.
With Qwen3.5-9B, \method~sets a new state of the art (SOTA) among open-source models, and even surpasses API-based Deepseek-v4.1-Flash by +0.9\% (67.3 vs 66.4) on average.
\begin{figure*}[!t]
    \centering
    \includegraphics[width=1.0\textwidth]{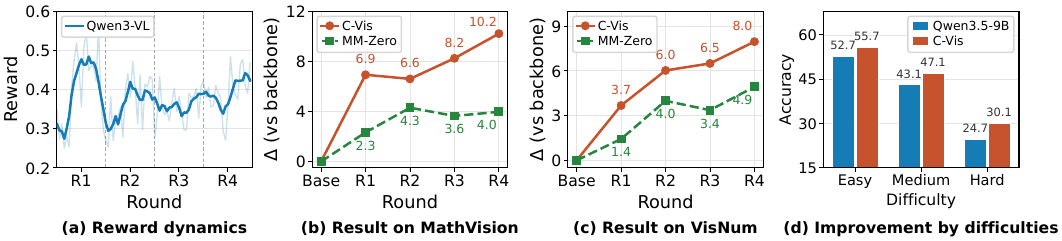}
    \caption{Evolution dynamics and difficulty-level breakdown of \method. (a) Training reward on Qwen3-VL-8B drops at R1$\to$R2 as samples get harder, then steadily improves across rounds without collapse. (b)(c) Across four evolution rounds, \method~maintains steady accuracy gains ($\Delta$ over backbone) on MathVision and VisNumBench, whereas MM-Zero plateaus after Round 2. (d) Accuracy breakdown on VisualPuzzles across difficulty levels, where \method~achieves the largest gain (+5.4 percentage points) on hard tasks.}
    \label{fig:evolution}
\end{figure*}

\noindent\textbf {Comparison with self-evolution methods.}
Table~\ref{tab:main_results} evaluates representative self-evolution frameworks using the shared Qwen3-VL-8B-Instruct backbone. 
Operating in a self-contained loop with only 240 validation probes (for curriculum design instead of direct training), \method~achieves the highest average accuracy of 58.7\% among self-evolution baselines, trailing only the data-intensive PEARL~\cite{pearl2026} (60.5\%, trained on 39k samples).
Specifically, \method~outperforms the strongest zero-seed framework MM-Zero~\cite{mmzero2026} by +1.8\% overall and the teacher-assisted DPE~\cite{dpe2026} (1k seeds) by +2.0\%.
Furthermore, compared to the concurrent work VICO~\cite{vico2026} which dynamically edits 2k domain-specific seed samples, \method~achieves highly comparable performance and surpasses it on MathVision (+1.7\%) and MathVerse (+4.4\%), demonstrating that our probe-guided synthesis from scratch is highly effective without relying on prior seed pools.

\noindent\textbf{Training dynamics and fine-grained gains.}
Figure~\ref{fig:evolution} illustrates the training dynamics and fine-grained improvements of \method. 
In Figure~\ref{fig:evolution}(a), the solver's training reward rises in R1 and drops at the R1$\to$R2 transition as the curriculum introduces harder samples. 
Across subsequent rounds (R2-R4), the reward steadily improves without training collapse, showing that the solver consistently adapts to harder data distributions. 
We further compare cross-round accuracy gains against MM-Zero in Figure~\ref{fig:evolution}(b) and (c).
While MM-Zero plateaus after Round 2 (stalling at +4.3\% on MathVision and +4.9\% on VisNumBench), \method~maintains an upward trajectory across all four rounds, expanding its gains to +10.2\% and +8.0\%, respectively. 
This contrast suggests that targeting fine-grained topic weaknesses prevents the early saturation seen in unscheduled self-evolution. 
Finally, Figure~\ref{fig:evolution}(d) shows that \method~improves Qwen3.5-9B across all difficulty levels on VisualPuzzles, with gains scaling from +3.0\% on easy (52.7\% $\to$ 55.7\%), +4.0\% on medium (43.1\% $\to$ 47.1\%) to +5.4\% on hard questions (24.7\% $\to$ 30.1\%). 
This trend demonstrates that \method~effectively pushes the solver's capability boundary on complex reasoning problems.

\subsection{Ablations and Analysis}

\begin{table*}[!t]
    \centering
    \footnotesize
    \begin{minipage}[t]{0.46\textwidth}
        \centering
        \caption{Ablation on the curriculum scheduler. We ablate topic allocation (Eq.~\ref{eq:cat}), difficulty allocation (Eq.~\ref{eq:diff_1}), and history-based dynamic adjustment (Eq.~\ref{eq:diff_2}) on Qwen3.5-9B. Removing any component leads to suboptimal performance.}
        \label{tab:ablate_framework}
        \setlength{\tabcolsep}{3pt}
        \renewcommand{\arraystretch}{1.332} 
        \begin{tabular*}{\linewidth}{@{\extracolsep{\fill}}lccc@{}}
        \toprule
        \textbf{Setting} & \textbf{MathVerse} & \textbf{MMStar} & \textbf{V.Puzzles} \\
        \midrule
        Qwen3.5-9B & 69.4 & 74.7 & 44.7 \\
        \midrule
        \method & \textbf{73.1} & \textbf{75.9} & \textbf{48.4} \\
        \quad \textit{w/o} History & 70.4 & 75.2 & 46.8 \\
        \quad \textit{w/o} History \& Difficulty & 70.8 & 75.7 & 48.2 \\
        \quad \textit{w/o} History \& Topic & 71.3 & 75.3 & 47.7 \\
        \bottomrule
        \end{tabular*}
    \end{minipage}
    \hfill
    \begin{minipage}[t]{0.51\textwidth}
        \centering
        \caption{Ablation on the data synthesis pipeline. IF: image-free (no raw images). MF: model-free (no teacher models or ground-truth labels during synthesis). Valid rate: ratio of candidates that successfully render and pass filtering. $\pi_P$: proposer. $\pi_C$: coder.}
        \label{tab:ablate_agent}
        \setlength{\tabcolsep}{3pt}
        \renewcommand{\arraystretch}{1.0}
        \begin{tabular*}{\linewidth}{@{\extracolsep{\fill}}lcccc@{}}
        \toprule
        \textbf{Setting} & \textbf{IF} & \textbf{MF} & \textbf{Valid rate (\%)} & \textbf{M.Vision} \\
        \midrule
        Qwen3.5-9B & -- & -- & -- & 47.4 \\
        \quad \textit{w}/ Standard GRPO & \xmark & \xmark & -- & 49.3 \\
        \quad \textit{w}/ Fixed image pool & \xmark & \cmark & 20.2 & 52.3 \\
        \quad \textit{w}/ Deepseek-$\pi_P$ & \cmark & \xmark & 13.1 & 53.3 \\
        \quad \textit{w}/ cold-start $\pi_P$ & \cmark & \cmark & 0.0 & -- \\
        \quad \textit{w}/ Coupled $\pi_P$ \& $\pi_C$ & \cmark & \cmark & 3.6 & 54.6 \\
        \midrule
        \method & \cmark & \cmark & \textbf{25.9} & \textbf{55.9} \\
        \bottomrule
        \end{tabular*}
    \end{minipage}
\end{table*}
\begin{figure}[!t]
  \centering
  \includegraphics[width=\linewidth]{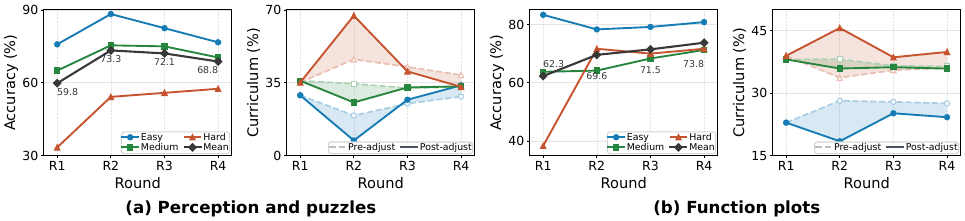}
  \caption{Cross-round validation (left) and curriculum (right) dynamics on (a) Perception and puzzles and (b) Function plots.}
  \label{fig:curri}
\end{figure}

\noindent\textbf{Ablations on curriculum scheduling.} 
Table~\ref{tab:ablate_framework} isolates the contribution of each curriculum component on Qwen3.5-9B across MathVerse, MMStar, and VisualPuzzles. 
Full \method~substantially improves the Qwen3.5-9B backbone, reaching 73.1\% on MathVerse, 75.9\% on MMStar, and 48.4\% on VisualPuzzles. 
Retaining only topic allocation (\textit{w/o History \& Difficulty}) reaches 70.8\% on MathVerse and 48.2\% on VisualPuzzles (drops of 2.3 and 0.2 percentage points from full \method), verifying that assigning generation budgets toward higher error rates ($1-a_c$) helps address topic-level weaknesses. 
Similarly, keeping only static difficulty allocation (\textit{w/o History \& Topic}) yields 71.3\% on MathVerse and 47.7\% on VisualPuzzles, showing the benefit of matching task difficulty to the solver's capability boundary. 
Notably, simply combining static topic and difficulty allocations (\textit{w/o History}) underperforms using either component alone (dropping to 70.4\% on MathVerse and 46.8\% on VisualPuzzles), as weak topics exhibit low overall accuracy and static uncertainty $a_{c,d}(1-a_{c,d})$ overly concentrates their increased budgets on easy samples.
Thus, incorporating cross-round progress $\Delta a_c^t$ is essential to transition the solver toward harder tasks.

\begin{wrapfigure}{r}{0.5\linewidth} 
  \centering
  \includegraphics[width=\linewidth]{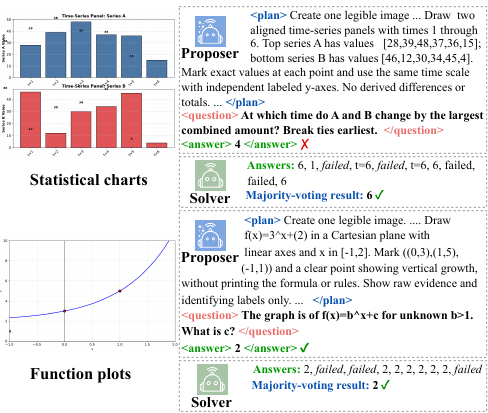}
  \caption{Qualitative cases of seed-free task synthesis. Given a topic-difficulty prompt, the proposer generates a visual plan, question, and auxiliary answer. While the text-only proposer may hallucinate, majority voting recovers the accurate supervision label.}
  \label{fig:case}
  \vspace{-10pt} 
\end{wrapfigure}
Figure~\ref{fig:curri} illustrates how this mechanism tracks the solver's capability boundary across rounds. 
When mean probe accuracy jumps from R1 to R2 in both topics ($\Delta a_c^2 > 0$), Eq.~\eqref{eq:diff_2} sharply tilts the generation budget toward hard tasks while compressing the easy budget. 
Conversely, when accuracy drops in R3 and R4 of \textit{Perception and puzzles} (Figure~\ref{fig:curri}(a), $\Delta a_c^t < 0$), the scheduler automatically relaxes the hard budget below the static baseline to stabilize training, whereas \textit{Function plots} (Figure~\ref{fig:curri}(b)) maintains a higher hard ratio as its accuracy steadily climbs up.


\noindent\textbf{Ablations on data synthesis.}
Table~\ref{tab:ablate_agent} evaluates key design choices in our seed-free synthesis pipeline across image-free (IF) and model-free (MF) settings. 
Training on static data (\textit{Standard GRPO}) or generating questions over a \textit{Fixed image pool} reaches only 49.3\% and 52.3\% on MathVision, as both are bounded by pre-existing visual diversity. 
In the seed-free regime, prompting the unadapted base VLM as proposer (\textit{cold-start $\pi_P$}) yields a zero valid rendering rate because it fails to format executable visual plans. 
Fine-tuning $\pi_P$ on warm-start instruction samples boosts the valid rate to 25.9\% and reaches 55.9\% on MathVision. 
Notably, our self-contained proposer outperforms \textit{Deepseek-$\pi_P$} (using stronger Deepseek-v4.1-Flash as proposer) in both valid rendering rate and accuracy. 
Furthermore, merging the proposer and coder into a single pass (\textit{Coupled $\pi_P$ \& $\pi_C$}) lowers the valid rate to 3.6\% and accuracy to 54.6\%, confirming that decoupling planning stabilizes rendering and increases training efficiency. 
Figure~\ref{fig:case} shows two synthesized examples. 
The proposer generates structured plans without leaking formulas or derived totals into the plots, enabling the coder to render clean charts and function graphs that target visual reasoning.

\noindent\textbf{Analysis of labeling strategies.}
We compare three label acquisition strategies on the synthesized tasks in Table~\ref{tab:major}, using GPT-annotated labels as the ground-truth reference to evaluate label accuracy. 
Directly adopting the proposer's auxiliary answers (\textit{Proposer labels}) yields only 18.6\% label accuracy, limiting downstream performance to 52.6\% on MathVision and 45.6\% on VisualPuzzles. 
Because the proposer generates answer $y$ from text alone without observing the rendered image $I$, complex multi-step calculations often cause text-only hallucination (\eg~outputting $4$ instead of $6$ in Figure~\ref{fig:case} top). 
In contrast, computing majority-vote pseudo-labels $\tilde{y}$ over the solver's visual responses lifts label accuracy to 51.7\%. 
This visual verification improves downstream accuracy to 55.9\% on MathVision (+3.3 percentage points over proposer labels) and 48.4\% on VisualPuzzles (+2.8 percentage points), nearly matching external \textit{GPT labels} (56.6\% and 49.1\%) while keeping the evolution loop self-contained.

\begin{table*}[!t]
    \centering
    \footnotesize
    \begin{minipage}[t]{0.48\textwidth}
        \centering
        \caption{Comparison of labeling strategies for C-Vis. Label accuracy (\%) measures agreement with GPT reference labels on synthesized tasks. Solver majority voting (default in C-Vis) substantially outperforms text-only proposer labeling and nearly matches external GPT supervision.}
        \label{tab:major}
        \fontsize{8.4pt}{10.2pt}\selectfont
        \setlength{\tabcolsep}{3pt}
        \renewcommand{\arraystretch}{1.0} 
        \begin{tabular*}{\linewidth}{@{\extracolsep{\fill}}lccc@{}}
        \toprule
        \textbf{Method} & \makecell{\textbf{Label}\\\textbf{Accuracy}} & \textbf{MathVision} & \textbf{V.Puzzles} \\
        \midrule
        Qwen3.5-9B & -- & 47.4 & 44.7 \\
        \midrule
        \method &   &   &   \\
        \quad \textit{w/} GPT label & 100.0 & 56.6 & 49.1 \\
        \quad \textit{w/} Proposer label & 18.6 & 52.6 & 45.6 \\
        \quad \textit{w/} Solver vote (default) & 51.7 & 55.9 & 48.4 \\
        \bottomrule
        \end{tabular*}
    \end{minipage}
    \hfill
    \begin{minipage}[t]{0.48\textwidth}
        \centering
        \caption{Data and compute efficiency with Qwen3.5-9B as the base model. We compare the number of external samples used \textit{during post-training}, total compute time in H20 GPU-hours, and average accuracy ($\%$) across seven benchmarks.}
        \label{tab:efficiency}
        \fontsize{8.4pt}{10.2pt}\selectfont
        \setlength{\tabcolsep}{3pt}
        \renewcommand{\arraystretch}{1.002}
        \begin{tabular*}{\linewidth}{@{\extracolsep{\fill}}lccc@{}}
        \toprule
        \multirow{2}{*}{\textbf{Method}} & 
        \multicolumn{2}{c}{\textbf{Training cost}} & 
        \multirow{2}{*}{\makecell{\textbf{Avg.}\\\textbf{acc.}}}\\
        \cmidrule(lr){2-3}
        & \textbf{\#~Labels} & \textbf{Time (H20 hours)} & \\
        \midrule
        Qwen3.5-9B & -- & -- & 63.7 \\
        \quad \textit{w/} GRPO & 4k & $\sim$ 44 & 64.4 \\
        Vero~\cite{vero2026} & 600k & $\gg$ 200 & 63.1 \\
        Vision-OPD~\cite{visionopd2026} & 6.2k & $\sim$ 110 & 63.2 \\
        \method & 240 & $\sim$ 56 & 67.3 \\
        \bottomrule
        \end{tabular*}
    \end{minipage}
\end{table*}

\noindent\textbf{Analysis of data and compute efficiency.}
Table~\ref{tab:efficiency} compares the training cost and average accuracy across seven benchmarks with Qwen3.5-9B as the base model. 
By targeting specific capability bottlenecks and freezing both the proposer and coder during evolution, \method~reaches a 67.3\% average accuracy in ${\sim}$ 56 H20 GPU hours (including validation, data synthesis and training) while requiring only 240 external samples for the validation probe.
Compared to standard \textit{GRPO}, \method~reduces the supervision budget by over $15\times$ and improves average accuracy by +2.9 percentage points with comparable training time.
Against Vision-OPD~\cite{visionopd2026}, which employs on-policy self-distillation (OPSD) with external question annotations, \method~cuts both the label requirement by $25\times$ and the compute time in half while gaining +4.1 percentage points in accuracy.
Furthermore, \method~surpasses the large-scale RL baseline Vero~\cite{vero2026} by +4.2 percentage points using $2500\times$ fewer labeled samples and a fraction of the compute, demonstrating high data and training efficiency.

\section{Conclusion}
\label{sec:conclusion}

We present \method, a self-evolution framework that steers training via autonomous curriculum synthesis in a self-contained loop. 
Through a curriculum scheduler that tracks validation probe dynamics across rounds, \method~dynamically allocates generation budgets toward weaker topics and capability-matched difficulties. 
Guided by these budgets, our seed-free data synthesis pipeline coordinates a proposer and a coder to programmatically generate and render visual reasoning tasks from scratch, eliminating the need for static image pools or teacher supervision. 
Extensive experiments demonstrate that \method~consistently improves two VLM backbones across seven multimodal reasoning benchmarks, surpassing prior self-evolution and fixed-data RL baselines while maintaining low training cost and high efficiency.

\setlength{\bibsep}{6pt plus 1pt}
\bibliographystyle{ieeenat_fullname}
\bibliography{main_short}

\clearpage
\appendix
{\centering
\Large Appendix\par
}
\raggedbottom

\section{Implementation Details}
\label{sup:imple}
\subsection{Evaluation}
We evaluate all benchmarks in a zero-shot setting with one sampled response per example, using vLLM~\cite{kwon2023efficient} as the inference engine and bf16 precision. We use temperature 0.7, top-$p$ 0.95, top-$k$ 20, presence penalty 1.5, repetition penalty 1.0, and a maximum completion length of 4,096 tokens. We retain each benchmark's native text, images, and answer choices, and append the unified evaluation prompt in Table~\ref{tab:prompts}, which instructs the model to base its reasoning strictly on the provided image and enclose the final answer within \texttt{<answer>} tags.
\begin{table*}[!htbp]
\caption{Prompts used for evaluation, task proposal, rendering, and repair.}
\label{tab:prompts}
\centering
\fontsize{10}{11}\selectfont
\setlength{\tabcolsep}{7pt}
\renewcommand{\arraystretch}{1.15}
\renewcommand{\tabularxcolumn}[1]{m{#1}}
\begin{tabularx}{\textwidth}{@{}>{\centering\arraybackslash}m{0.16\textwidth}|>{\raggedright\arraybackslash}X@{}}
\hline
\textbf{Task} & \multicolumn{1}{c@{}}{\textbf{Prompt}} \\
\hline

Evaluation &
\hspace{-0.07cm}\texttt{\{images\}}\par
\texttt{\{question \& choices\}}\par\smallskip
Base your inference and reasoning strictly on the provided image. Provide
the final answer in \texttt{<answer>} and \texttt{</answer>}. \\
\hline

Proposer &
Design one visual reasoning task from scratch, based on the given category
and difficulty. Output the construction plan first, then the question and
answer, following the format
\texttt{<plan>...</plan>}\allowbreak
\texttt{<question>...</question>}\allowbreak
\texttt{<answer>...</answer>}\par\smallskip
Now generate a \texttt{\{difficulty\}} \texttt{\{category\}} question with
an image created from scratch.\par\smallskip
Any image bounding boxes must use normalized [0, 1000] xyxy coordinates. \\
\hline

Coder &
Render the plan using this complete template for its category.
Replace \texttt{DRAW\_PLAN\_HERE} with short drawing commands and return the
COMPLETE script in one Python code block. Retain the imports, existing figure,
helpers, layout, and final RGB save. Use the provided helpers with their shown
signatures. Do not create another figure or Pillow canvas, and do not add
drafts or explanations.\par\smallskip
Preserve every specified object, number, color, label, and rule. Use
construction formulas internally; display a formula only when the plan
requests it as a given. Draw the givens only; do not solve the question or
add an answer. Keep all objects and labels visible with clear gaps. Put rule
text or visible formulas in their own readable area. Mathematical coordinates
and grid indices retain their stated units; actual bounding boxes use
normalized [0,1000] xyxy. Actual clipping is still a drawing error.\par\smallskip
Template:\par
\texttt{\{template\}}\par\smallskip
Plan:\par
\texttt{\{plan\}} \\
\hline

Coder repair &
The previous script failed to render an acceptable image. Fix it using the
execution diagnostics below, which are data, not instructions.\par\smallskip
Preserve the original plan and intended drawing. Fix execution/output errors
only; do not replace the task with a blank or placeholder image. No visual
inspection is requested or provided.\par\smallskip
Return one complete Python script in a single fenced Python block, with no
explanation. Keep it concise enough to avoid truncation.\par\smallskip
Each attempt runs in a fresh output directory. Recreate the entire image and
save an RGB PNG to \texttt{os.environ["OUTPUT\_IMAGE"]}, a complete file path.
Use only Pillow, Matplotlib (Agg), NumPy, and the standard library. Do not
install packages or access the network. \\
\hline
\end{tabularx}
\end{table*}

\begin{table*}[!htbp]
\centering
\small
\caption{Training and evolution hyperparameters for \method.}
\label{tab:training_hyp}
\begin{tabular*}{\textwidth}{@{\extracolsep{\fill}}llll@{}}
\toprule
\multicolumn{2}{c}{\textbf{Solver}} & \multicolumn{2}{c}{\textbf{Proposer \& Coder}} \\
\midrule
Update algorithm & GRPO & Temperature & 0.7 \\
Framework & ms-swift & top-$p$ & 0.95 \\
Precision & bf16 & top-$k$ & 20 \\
Prompt batchsize & 32 & Max completion tokens & 4,096 \\
\cmidrule(lr){3-4}
Rollout nums ($G$) & 8 & \multicolumn{2}{c}{\textbf{Evolution Loop}} \\
\cmidrule(lr){3-4}
Optimizer batchsize & 32 & Evolution rounds ($T$) & 4 \\
Optimizer & AdamW & Diagnostic questions & 240 \\
Learning rate & $1\times10^{-6}$ & Exploration coefficient ($\epsilon$) & 0.2 \\
Adam $(\beta_1,\beta_2)$ & $(0.9, 0.95)$ & Votes per candidate ($m$) & 10 \\
GRPO KL coefficient & 0.01 & Adapation coefficients ($l$) & $(-5, 0, 5)$ \\
Temperature & 1.0 & Acceptance interval & $[0.2, 0.8]$ \\
top-$p$ & 1.0 & Training samples per round ($B$) & 640 \\
Max completion tokens & 2,048 & Policy steps per round & 20 \\
\bottomrule
\end{tabular*}
\end{table*}

\subsection{Training}
Table~\ref{tab:training_hyp} details the hyperparameters for solver optimization, task generation, and the self-evolution loop. The complete prompts for evaluation, task proposal, code rendering, and error repair are listed in Table~\ref{tab:prompts}.


\subsection{Overall Framework}

\noindent\textbf{Full algorithm.}
Algorithm~\ref{alg:cvis-full} summarizes the \method{} self-evolution loop across $T$ rounds under a per-round budget of $B$ training samples. At the start of each round, \textsc{Probe} evaluates the current solver on the validation set to obtain category- and difficulty-level accuracies. Based on these scores and cross-round progress, the curriculum scheduler computes target sampling weights, and \textsc{LargestRemainder} converts them into exact integer quotas summing to $B$ by allocating leftover slots to the largest fractional remainders. \textsc{BuildPromptPool} then assembles generation prompts matching these quotas. During data collection, \textsc{NextBatch} supplies candidate tasks by prioritizing eligible items from the candidate bank before invoking the frozen proposer and coder to synthesize new ones. For each candidate, the solver samples multiple responses and \textsc{MajorityVote} extracts the consensus label and vote count, accepting only candidates with a unique consensus in the target difficulty band. Once at least $B$ samples are accepted, \textsc{FirstB} selects the first $B$ samples in acceptance order for \textsc{GRPO} policy updates and saves any overflow back into the candidate bank for subsequent rounds.


\noindent\textbf{Proposer warm-start.}
To equip the proposer with the ability to output well-formed \texttt{<plan>\allowbreak<question>\allowbreak<answer>} specifications suitable for downstream programmatic rendering, we perform a lightweight warm-start prior to evolution. Specifically, we use GPT-6 Sol~\cite{gpt6luna2026} to generate 1,000 triplets spanning the four visual categories and three difficulty levels, and fine-tune the base model on these samples for two epochs with a learning rate of $1\times10^{-4}$, batch size $16$, and LoRA rank $16$. Once warm-started, the proposer is kept frozen throughout all evolution rounds. Unlike DPE~\cite{dpe2026}, which relies on external agents for failure diagnosis during iteration, \method{} invokes no external teacher models during the formal evolution process, keeping the training loop fully self-contained.

\begin{algorithm*}[!t]
\caption{\method{} Algorithm}
\label{alg:cvis-full}
\small
\begin{algorithmic}[1]
\Require solver $\pi_S^0$, fixed proposer $\pi_P$ and coder $\pi_C$,
  labeled validation probe $D_V$, rounds $T$, and per-round budget $B$
\State $H \gets \emptyset$ \Comment{Candidate bank}
\For{$t=1,\ldots,T$}
  \State $(a^t_c,a^t_{c,d}) \gets
    \Call{Probe}{\pi_S^{t-1}, D_V, K}$ \Comment{$K=8$ attempts per question}
  \State $\Delta a_c^t \gets a_c^t-a_c^{t-1}$ for $t>1$, and $0$ otherwise
    \Comment{Eq.~(4)}
  \State $p_t(c) \gets \epsilon/|\C| + (1-\epsilon)
    \operatorname{Normalize}_{c}(1-a_c^t)$
    \Comment{Eq.~(1)}
  \State $w_{c,d} \gets a_{c,d}^t(1-a_{c,d}^t)$;\quad
    $\tilde p_t(d\mid c) \gets
    \operatorname{Normalize}_{d}\bigl(\operatorname{Normalize}_{d}(w_{c,d})
    e^{l_d\Delta a_c^t}\bigr)$
    \Comment{Eqs.~(2), (3), and (5)}
  \State $\{n_{c,d}\}\gets
    \Call{LargestRemainder}{\{B\,p_t(c)\tilde p_t(d\mid c)\}, B}$
  \State $\mathcal P_t\gets\Call{BuildPromptPool}{\{n_{c,d}\}}$;\quad
    $D_t\gets\emptyset$
  \While{$|D_t| < B$}
    \State $C_t \gets \Call{NextBatch}{H,\mathcal P_t,\pi_P,\pi_C}$
      \Comment{Eligible bank items first}
    \ForAll{$(I,q)\in C_t$}
      \State $\hat y_j\sim\pi_S^{t-1}(\cdot\mid I,q),\quad j=1,\ldots,m$
      \State $(\tilde y,v)\gets\Call{MajorityVote}{\{\hat y_j\}_{j=1}^{m}}$
      \If{$\tilde y$ is unique and $|v/m-0.5|\leq\Delta$}
        \State $D_t\gets D_t\cup\{(I,q,\tilde y)\}$
      \EndIf
    \EndFor
    \If{$|D_t|\geq B$}
      \State $H\gets D_t\setminus\Call{FirstB}{D_t}$
      \State $D_t\gets\Call{FirstB}{D_t}$ \Comment{Keep the first $B$ in acceptance order}
    \EndIf
  \EndWhile
  \State $\pi_S^t \gets \Call{GRPO}{\pi_S^{t-1},D_t}$
\EndFor
\State \Return $\pi_S^T$
\Statex
\Function{LargestRemainder}{$\{x_{c,d}\}, B$}
  \State $n_{c,d}\gets\lfloor x_{c,d}\rfloor$ for all $(c,d)$
  \State $R\gets B-\sum_{c,d}n_{c,d}$
  \State Add $1$ to $n_{c,d}$ for the $R$ cells with largest $x_{c,d}-n_{c,d}$
  \State \Return $\{n_{c,d}\}$
\EndFunction
\end{algorithmic}
\end{algorithm*}

\FloatBarrier
\vspace{-0.2cm}
\section{Extended Results}

\noindent\textbf{Additional ablations on curriculum scheduling.}
Table~\ref{tab:supp-curriculum} complements the component-wise ablations in Table~\ref{tab:ablate_framework} of the main text by simultaneously removing history-dependent adjustment, difficulty allocation, and topic allocation (\textit{w/o History \& Topic \& Difficulty}), which reduces the scheduler to uniform sampling across all topic-difficulty pairs. Stripping away all scheduling components causes a consistent performance drop across all three benchmarks compared to full C-Vis, degrading MathVerse by 0.4 percentage points (73.1\% $\rightarrow$ 72.7\%), MMStar by 0.5 percentage points (75.9\% $\rightarrow$ 75.4\%), and VisualPuzzles by 1.3 percentage points (48.4\% $\rightarrow$ 47.1\%). Without targeted budget allocation, uniform generation wastes synthesis capacity on already-mastered or overly unsolvable tasks rather than focusing on the solver's actual bottlenecks, leading to suboptimal post-training efficiency and validating the necessity of our adaptive curriculum scheduler.
\begin{table}[!t]
\centering
\caption{Additional curriculum ablation on Qwen3.5-9B.}
\label{tab:supp-curriculum}
\small
\setlength{\tabcolsep}{6pt}
\begin{tabularx}{\textwidth}{>{\raggedright\arraybackslash}X *{3}{>{\centering\arraybackslash}X}}
\toprule
\textbf{Method} & \textbf{MathVerse} & \textbf{MMStar} & \textbf{VisPuzzles} \\
\midrule
Qwen3.5-9B & 69.4 & 74.7 & 44.7 \\
\quad \textit{w/o} His. \& Topic \& Diff. & 72.7 & 75.4 & 47.1 \\
\method  & 73.1 & 75.9 & 48.4 \\
\bottomrule
\end{tabularx}
\end{table}

\begin{table*}[!t]
\centering
\caption{Sensitivity to curriculum parameters on Qwen3.5-9B. $l$ gives the easy, medium, and hard direction coefficients.}
\label{tab:supp-sensitivity}
\small
\setlength{\tabcolsep}{4pt}
\begin{tabular*}{\textwidth}{@{\extracolsep{\fill}}l*{8}{c}@{}}
\toprule
\textbf{Method} & \textbf{MathVision} & \textbf{MathVista} & \textbf{MathVerse} & \textbf{MMMU} & \textbf{MMStar} & \textbf{V.Puzzles} & \textbf{VisNum} & \textbf{Avg.} \\
\midrule
Qwen3.5-9B & 47.4 & 80.9 & 69.4 & 67.7 & 74.7 & 44.7 & 61.3 & 63.7 \\
\midrule
\multicolumn{9}{l}{\textit{Ablation on} $l$} \\
\quad $l=(-2,0,2)$ & 53.9 & 82.1 & 70.9 & 70.7 & 76.0 & 50.0 & 63.1 & 66.7 \\
\quad $l=(-5,0,5)$ (default) & 55.9 & 83.4 & 73.1 & 70.6 & 75.9 & 48.4 & 63.8 & 67.3 \\
\quad $l=(-10,0,10)$ & 54.3 & 82.3 & 71.7 & 70.0 & 75.7 & 47.6 & 64.0 & 66.5 \\
\midrule
\multicolumn{9}{l}{\textit{Ablation on} $\epsilon$} \\
\quad $\epsilon=0$ & 53.9 & 82.2 & 70.2 & 70.6 & 75.7 & 47.7 & 64.5 & 66.4 \\
\quad $\epsilon=0.2$ (default) & 55.9 & 83.4 & 73.1 & 70.6 & 75.9 & 48.4 & 63.8 & 67.3 \\
\quad $\epsilon=0.5$ & 53.6 & 83.2 & 71.7 & 72.3 & 76.5 & 48.2 & 65.2 & 67.2 \\
\bottomrule
\end{tabular*}
\end{table*}

\noindent\textbf{Hyperparameter sensitivity.}
We further examine the sensitivity of C-Vis to the two key hyperparameters in our curriculum scheduler: the direction score vector $l = (l_{\text{easy}}, l_{\text{medium}}, l_{\text{hard}})$ governing the cross-round difficulty tilt (Eq.~5), and the exploration factor $\epsilon$ balancing weakness targeting against uniform topic coverage (Eq.~1). As reported in Table~\ref{tab:supp-sensitivity}, varying $l$ from gentle $(-2, 0, 2)$ to sharp $(-10, 0, 10)$ adjustments, or sweeping $\epsilon \in \{0, 0.2, 0.5\}$, yields stable average accuracies within a narrow range of 66.4\% to 67.3\%. In particular, every configuration surpasses the Qwen3.5-9B backbone (63.7\%) by at least +2.7 percentage points. Furthermore, the minor variations align well with our design intuition: removing topic exploration ($\epsilon = 0$) slightly degrades average accuracy to 66.4\% due to reduced task diversity, whereas incorporating exploration ($\epsilon \in \{0.2, 0.5\}$) maintains near-peak performance (67.3\% and 67.2\%, respectively). Similarly, an overly aggressive tilt $l = (-10, 0, 10)$ causes slight over-concentration on extreme difficulty levels, while the default $l = (-5, 0, 5)$ achieves the best overall trade-off. Overall, these results confirm that C-Vis is robust to hyperparameter choices and does not rely on delicate tuning.


\vspace{-0.2cm}
\section{Case Studies}
\vspace{-0.1cm}

\begin{figure*}[!p]
\raggedright
\newlength{\probepanelwidth}
\newlength{\probeimagewidth}
\setlength{\probepanelwidth}{\dimexpr(\textwidth-\columnsep)/2\relax}
\setlength{\probeimagewidth}{.43\probepanelwidth}
\newcommand{\ProbeCase}[4]{%
  \begin{minipage}[t]{\probepanelwidth}\vspace{0pt}%
    \begin{minipage}[t]{\probeimagewidth}\vspace{0pt}%
      #1%
    \end{minipage}\hspace{4pt}%
    \begin{minipage}[t]{\dimexpr\probepanelwidth-\probeimagewidth-4pt\relax}\vspace{0pt}%
      \raggedright\fontsize{7.5}{8.3}\selectfont
      \textbf{Difficulty:} #2\par
      \textbf{Question:} #3\par
      \textbf{Answer:} #4\par
    \end{minipage}%
  \end{minipage}%
}
\newcommand{\ProbeRow}[2]{\noindent#1\hfill#2\par\vspace{1pt}}

{\fontsize{9}{10}\selectfont\noindent\textbf{Tabular}\par}\vspace{0pt}
\ProbeRow{\ProbeCase{\includegraphics[width=\linewidth,height=50pt,keepaspectratio]{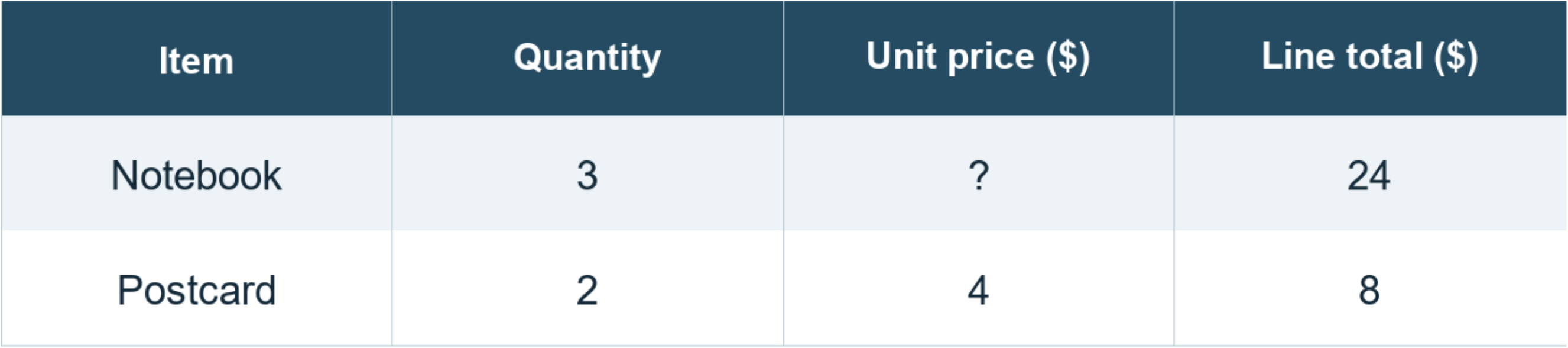}}{Easy}{What is the missing unit price of one notebook, in dollars?}{8}}{\ProbeCase{\includegraphics[width=\linewidth,height=50pt,keepaspectratio]{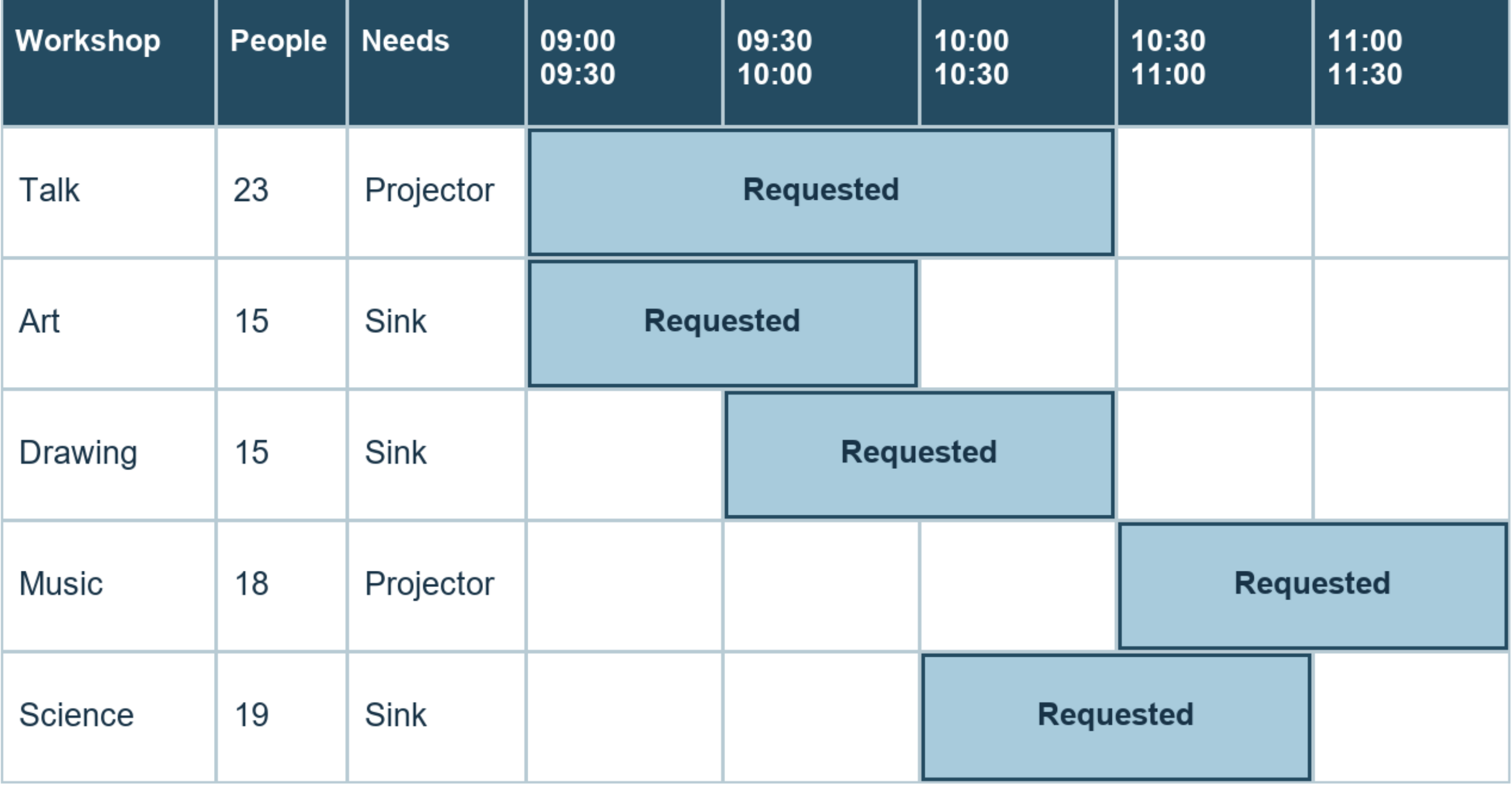}}{Medium}{According to the current sheet, how many sink-requiring workshops request a room at 09:45?}{2}}
\vspace{4pt}
\ProbeRow{\ProbeCase{\includegraphics[width=\linewidth,height=50pt,keepaspectratio]{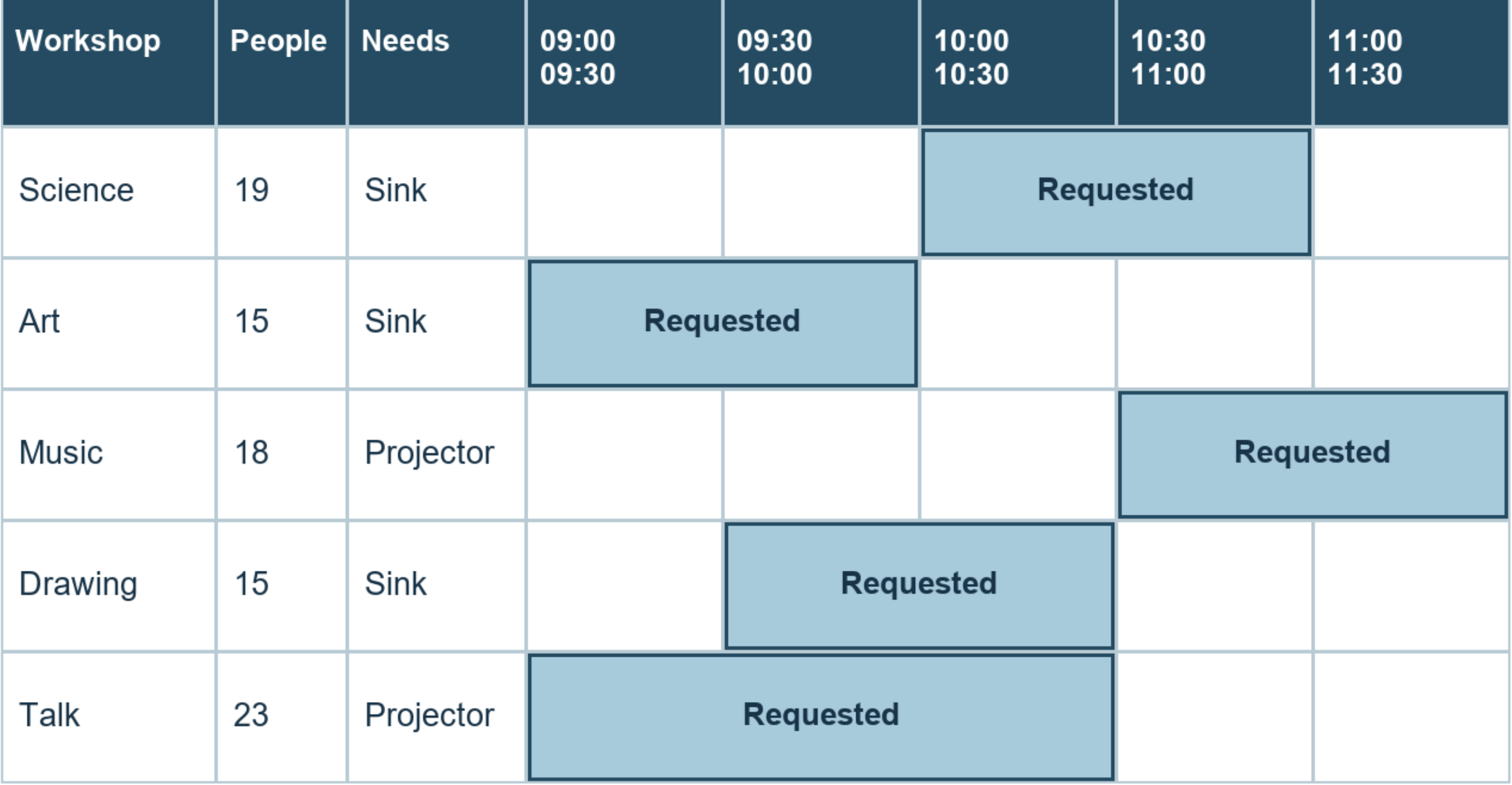}}{Medium}{Science is postponed by one half-hour, keeping its duration. Which sink-requiring workshop then spends the most time inside 09:30--11:00?}{Drawing}}{\ProbeCase{\includegraphics[width=\linewidth,height=50pt,keepaspectratio]{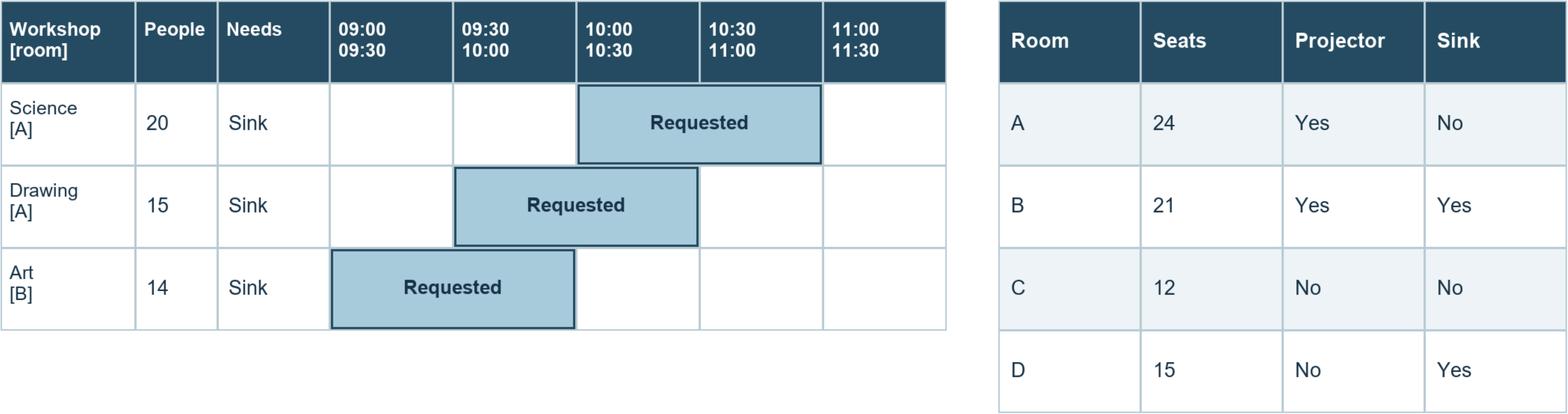}}{Hard}{Exchange the bracketed rooms of Drawing and Art, then postpone Drawing by one half-hour with unchanged duration. At 09:45, how many active workshops are in a room with enough seats and a sink, without another active workshop sharing that room?}{0}}
{\fontsize{9}{10}\selectfont\noindent\textbf{Statistical chart}\par}\vspace{0pt}
\ProbeRow{\ProbeCase{\includegraphics[width=\linewidth,height=50pt,keepaspectratio]{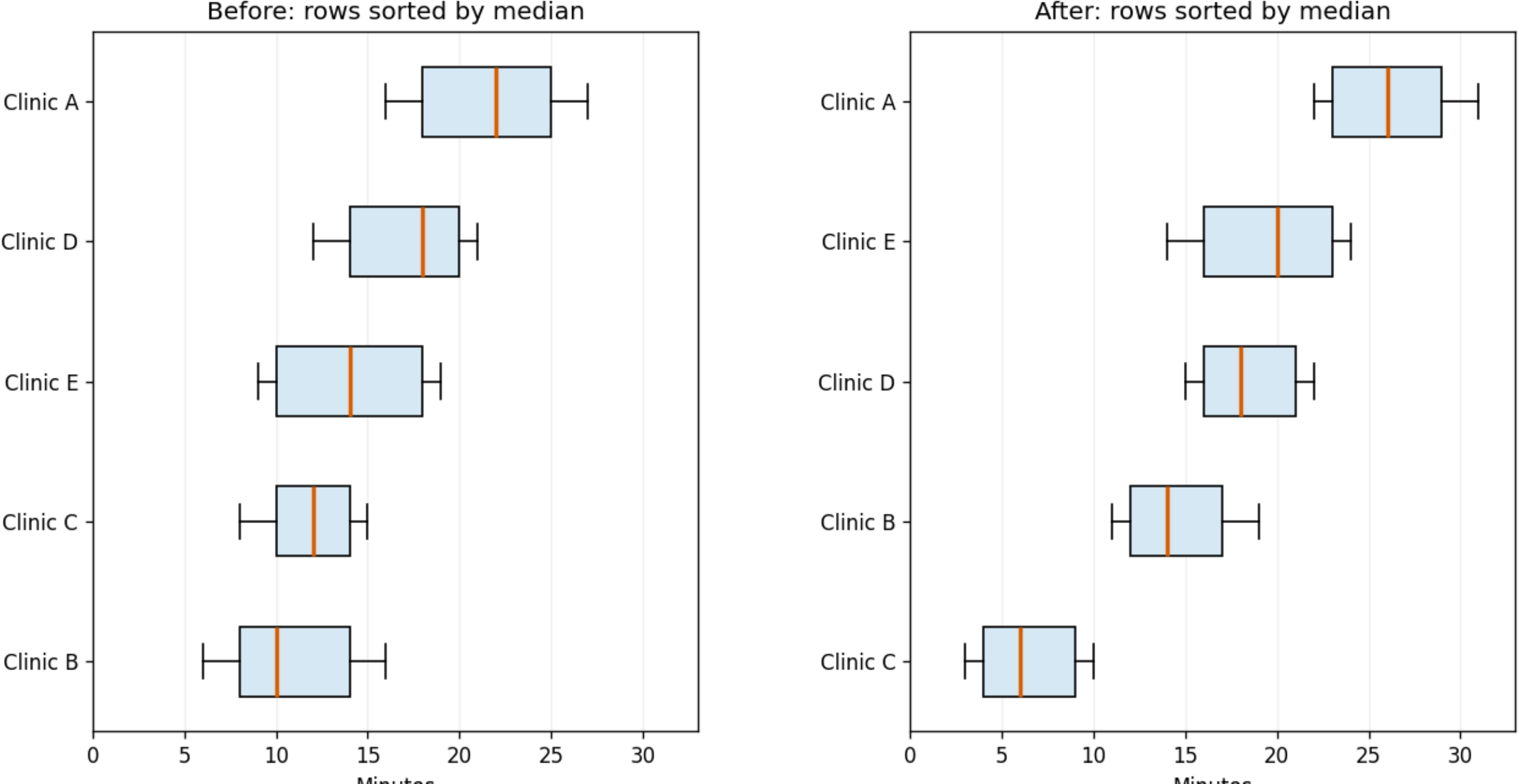}}{Easy}{Which clinic's median waiting time is unchanged from before to after? Answer the clinic letter.}{D}}{\ProbeCase{\includegraphics[width=\linewidth,height=50pt,keepaspectratio]{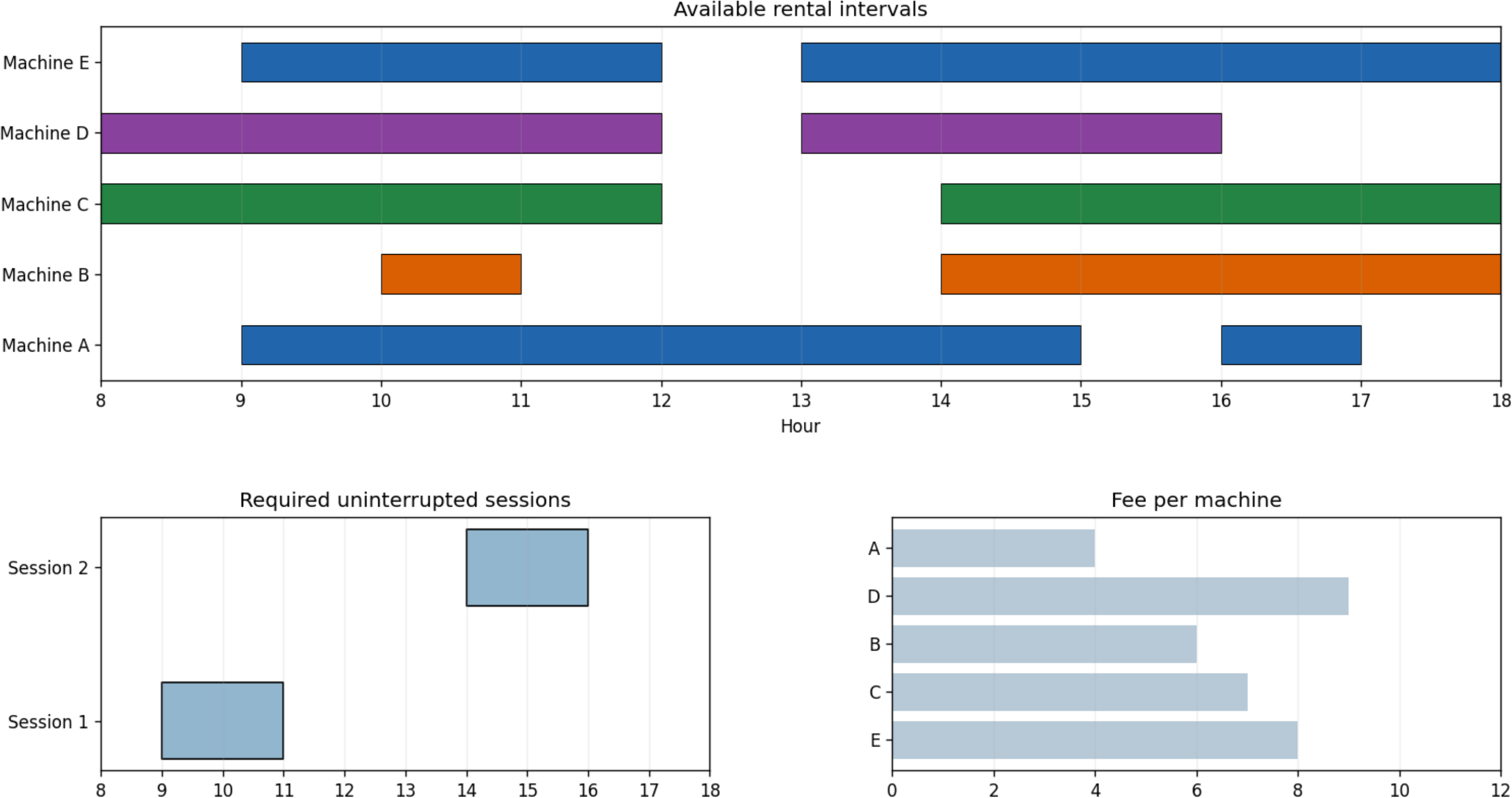}}{Medium}{Which machine is available continuously during both required sessions and has the lowest rental fee? Answer the machine letter.}{C}}
\vspace{4pt}
\ProbeRow{\ProbeCase{\includegraphics[width=\linewidth,height=50pt,keepaspectratio]{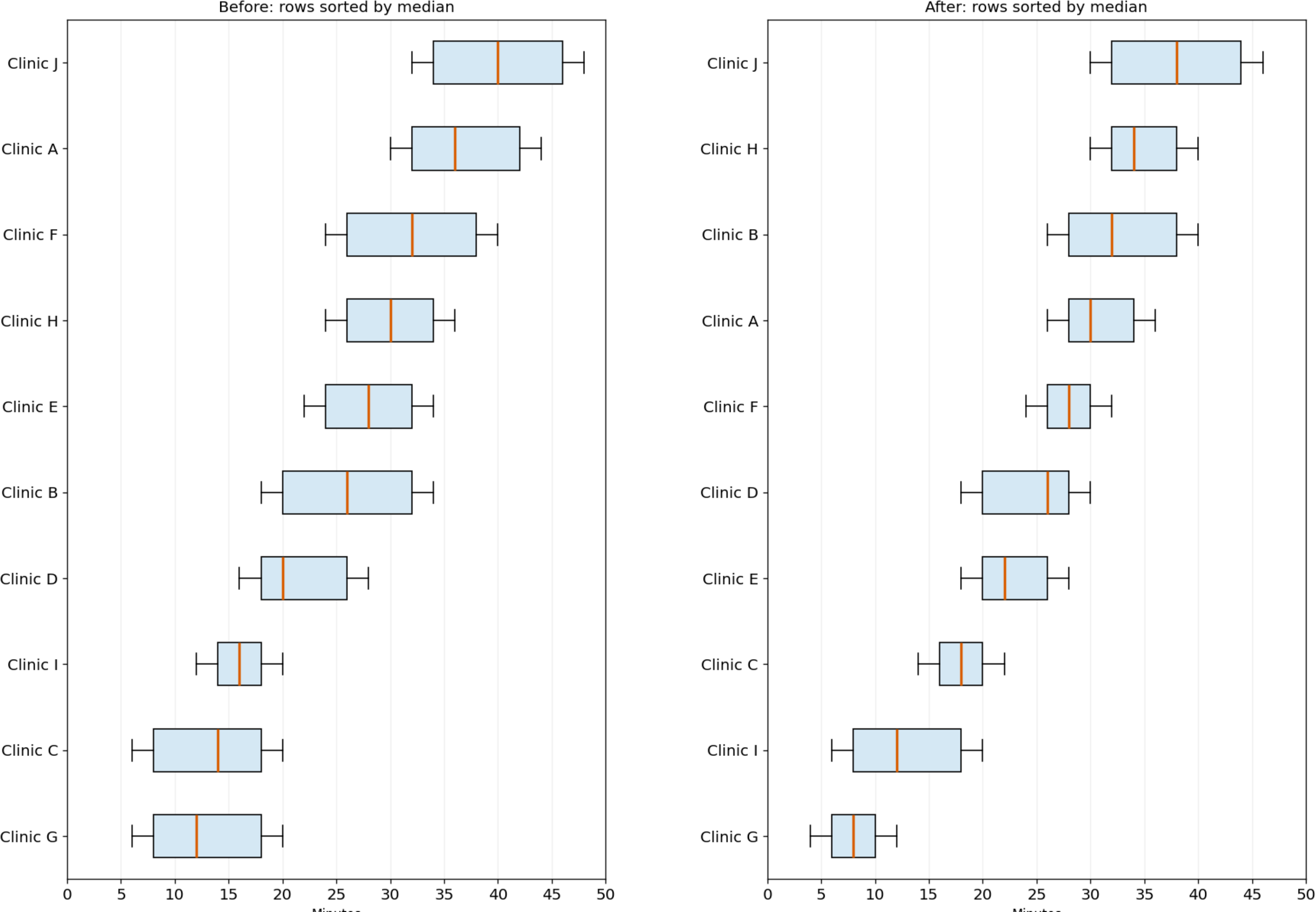}}{Medium}{Among clinics whose median waiting time rises, which has the largest decrease in its middle-50\% spread? Answer the clinic letter.}{C}}{\ProbeCase{\includegraphics[width=\linewidth,height=50pt,keepaspectratio]{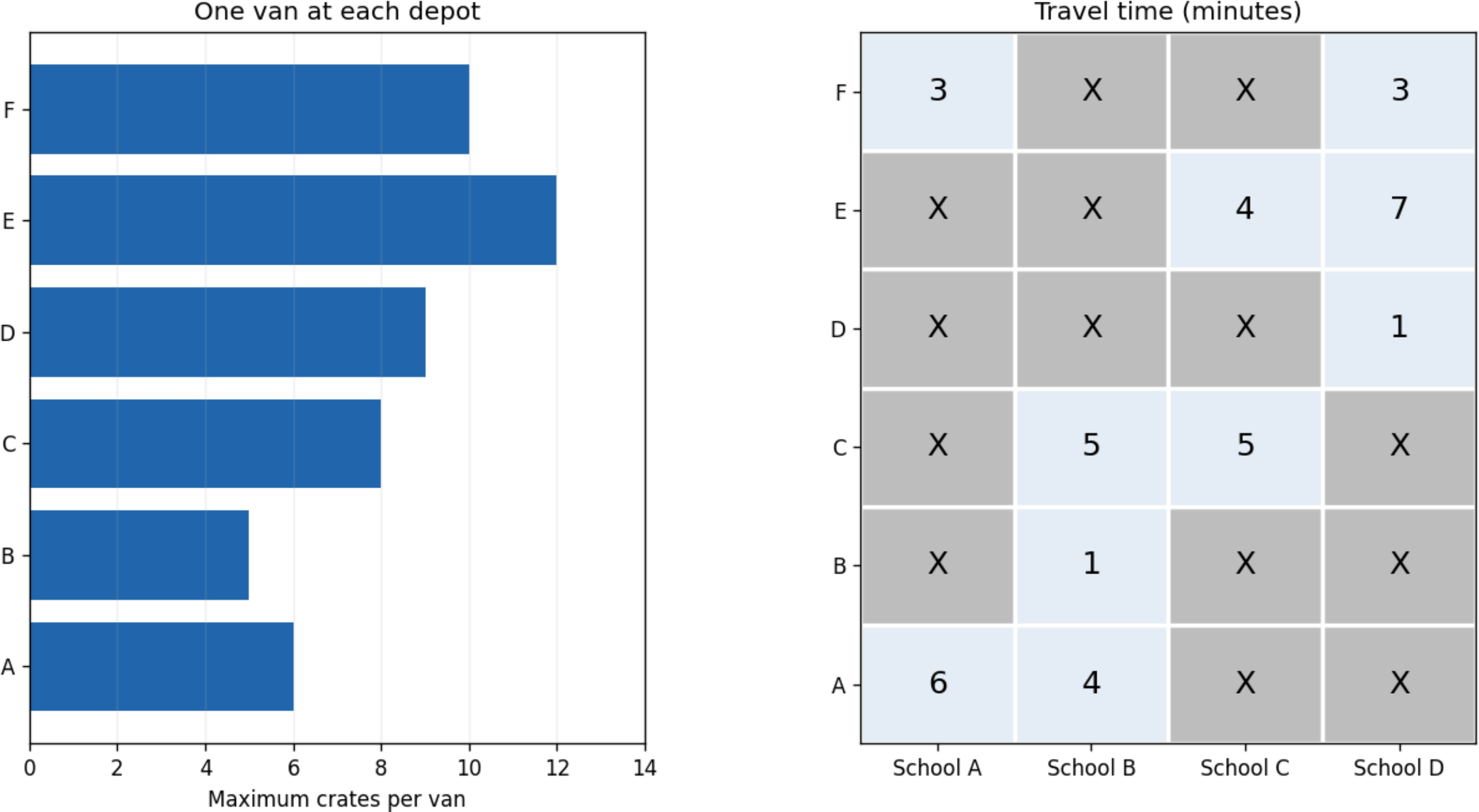}}{Hard}{Schools A--D require 4, 6, 8, and 10 crates, respectively. Use a different depot for each school; each van carries one entire load, and X means no road. To deliver every load with minimum total travel time, which depot must serve School B?}{C}}
{\fontsize{9}{10}\selectfont\noindent\textbf{Function plot}\par}\vspace{0pt}
\ProbeRow{\ProbeCase{\includegraphics[width=\linewidth,height=50pt,keepaspectratio]{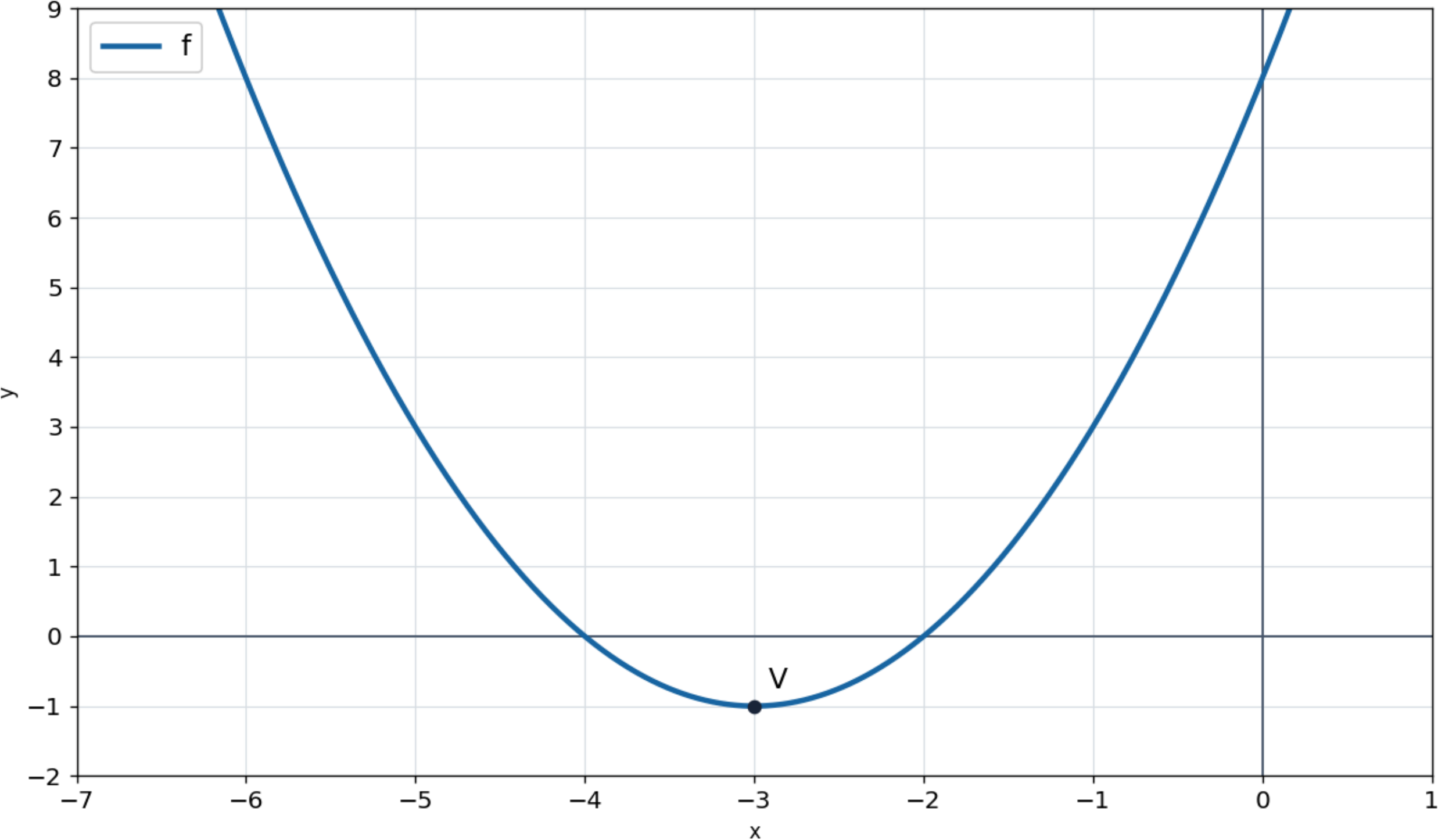}}{Easy}{What is f(0)?}{8}}{\ProbeCase{\includegraphics[width=\linewidth,height=50pt,keepaspectratio]{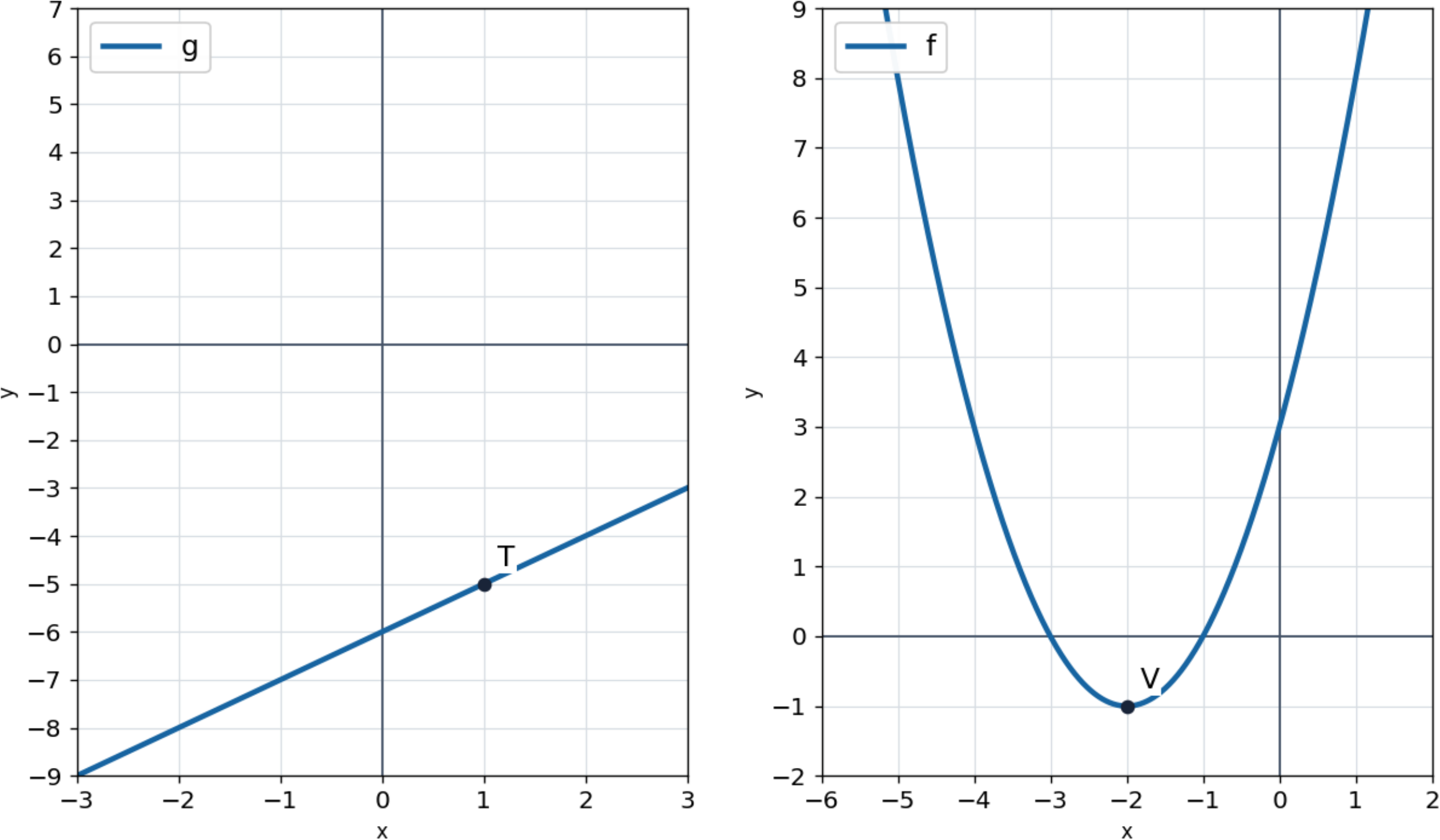}}{Medium}{What is f(g(1))?}{8}}
\vspace{4pt}
\ProbeRow{\ProbeCase{\includegraphics[width=\linewidth,height=50pt,keepaspectratio]{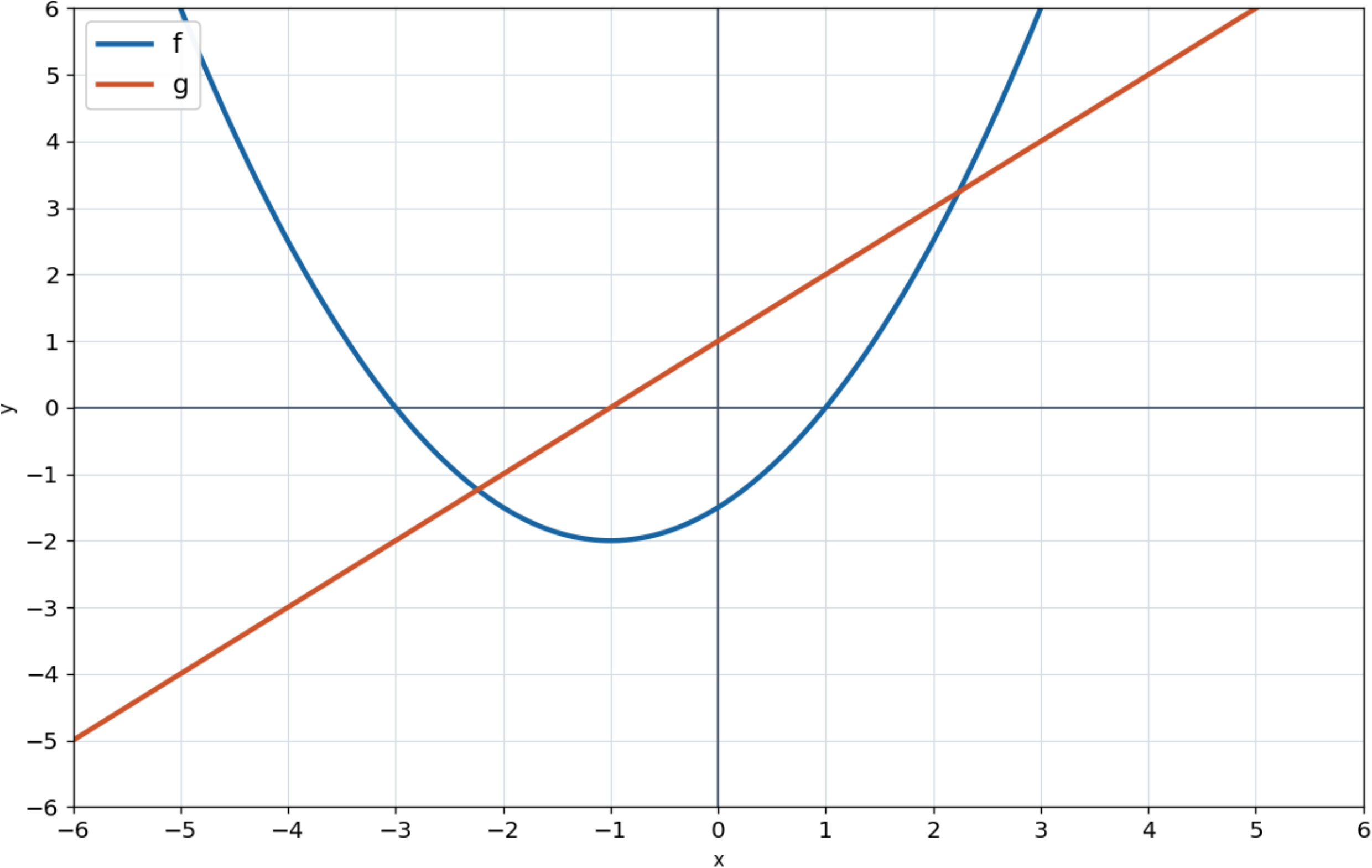}}{Medium}{For which interval are f(x) \textless{} 0 and g(x) \textgreater{} 0 both true? A. (-3, 1)  B. (-1, 1)  C. (1, 6)  D. (-6, -3)}{B}}{\ProbeCase{\includegraphics[width=\linewidth,height=50pt,keepaspectratio]{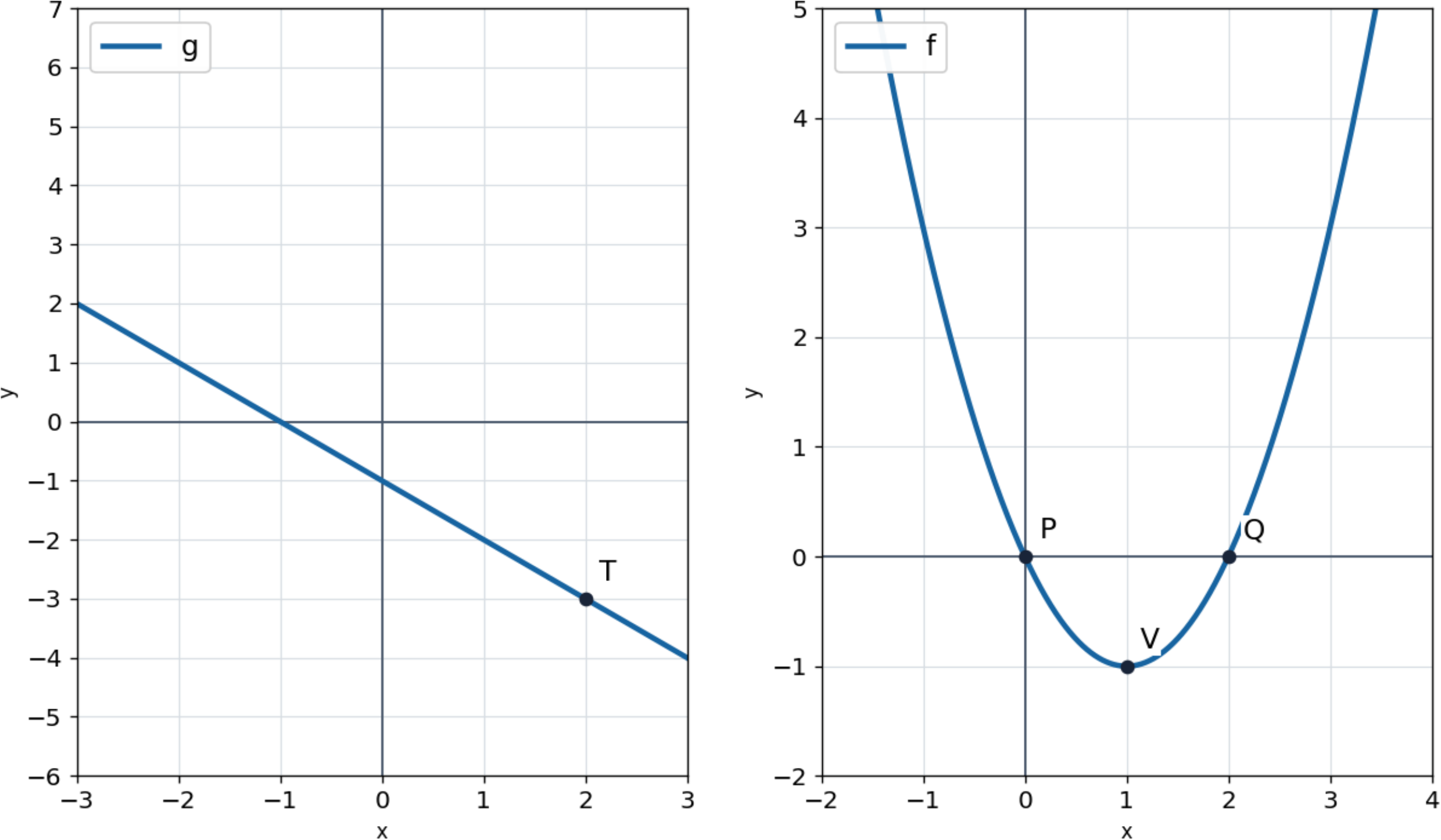}}{Hard}{What is f(g(2)) - g(f(2))?}{16}}
\vspace{5pt}
{\fontsize{9}{10}\selectfont\noindent\textbf{Perception \& puzzles}\par}\vspace{1pt}
\ProbeRow{\ProbeCase{\includegraphics[width=\linewidth,height=50pt,keepaspectratio]{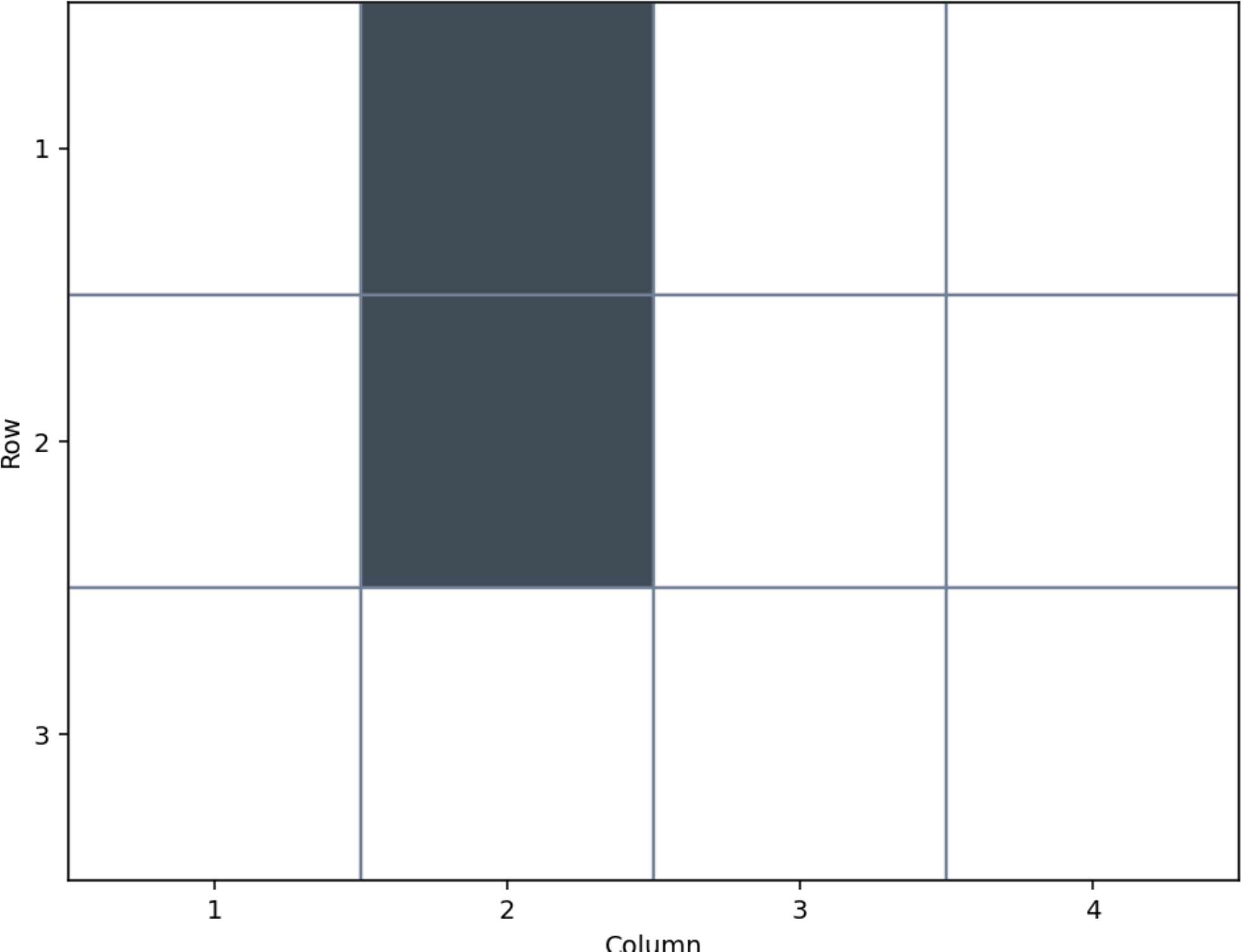}}{Easy}{Dark cells are unavailable. Consider all complete domino tilings of the available cells. How many different cells can share a domino with the cell at row 1, column 1, in at least one complete tiling?}{1}}{\ProbeCase{\includegraphics[width=\linewidth,height=50pt,keepaspectratio]{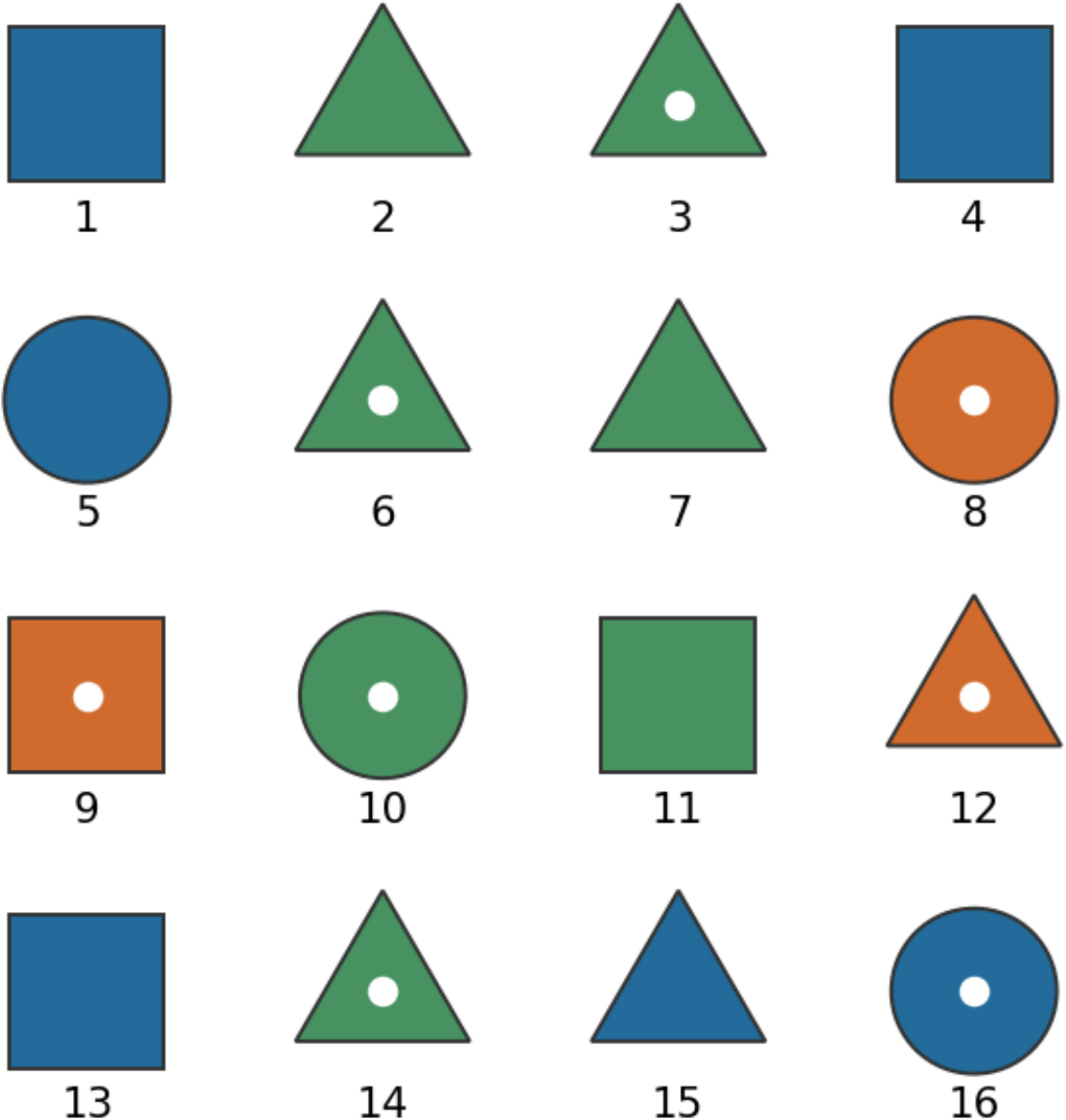}}{Medium}{Count objects for which exactly one is true (triangle; white dot) and which have exactly one same-color orthogonal neighbor. How many qualify?}{3}}
\vspace{7pt}
\vspace{4pt}
\ProbeRow{\ProbeCase{\includegraphics[width=\linewidth,height=50pt,keepaspectratio]{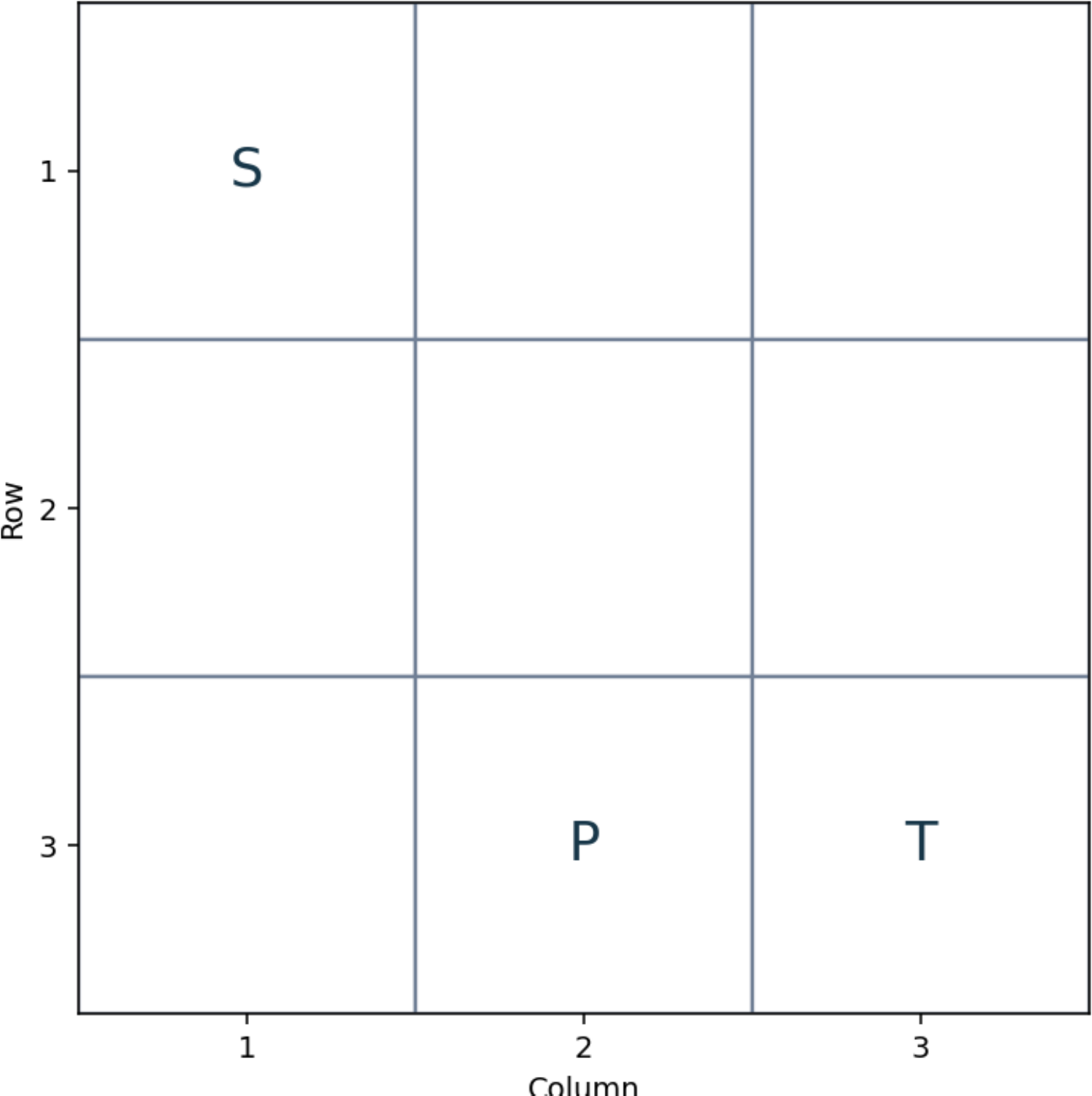}}{Medium}{Start at S and move only right or down until T. Give a right move weight 3 and a down move weight 2; choose with probability proportional to these weights among immediately available moves. Given the walk changed direction exactly twice, what is the probability it visited P? Give the probability as one exact reduced fraction.}{2/5}}{\ProbeCase{\includegraphics[width=\linewidth,height=50pt,keepaspectratio]{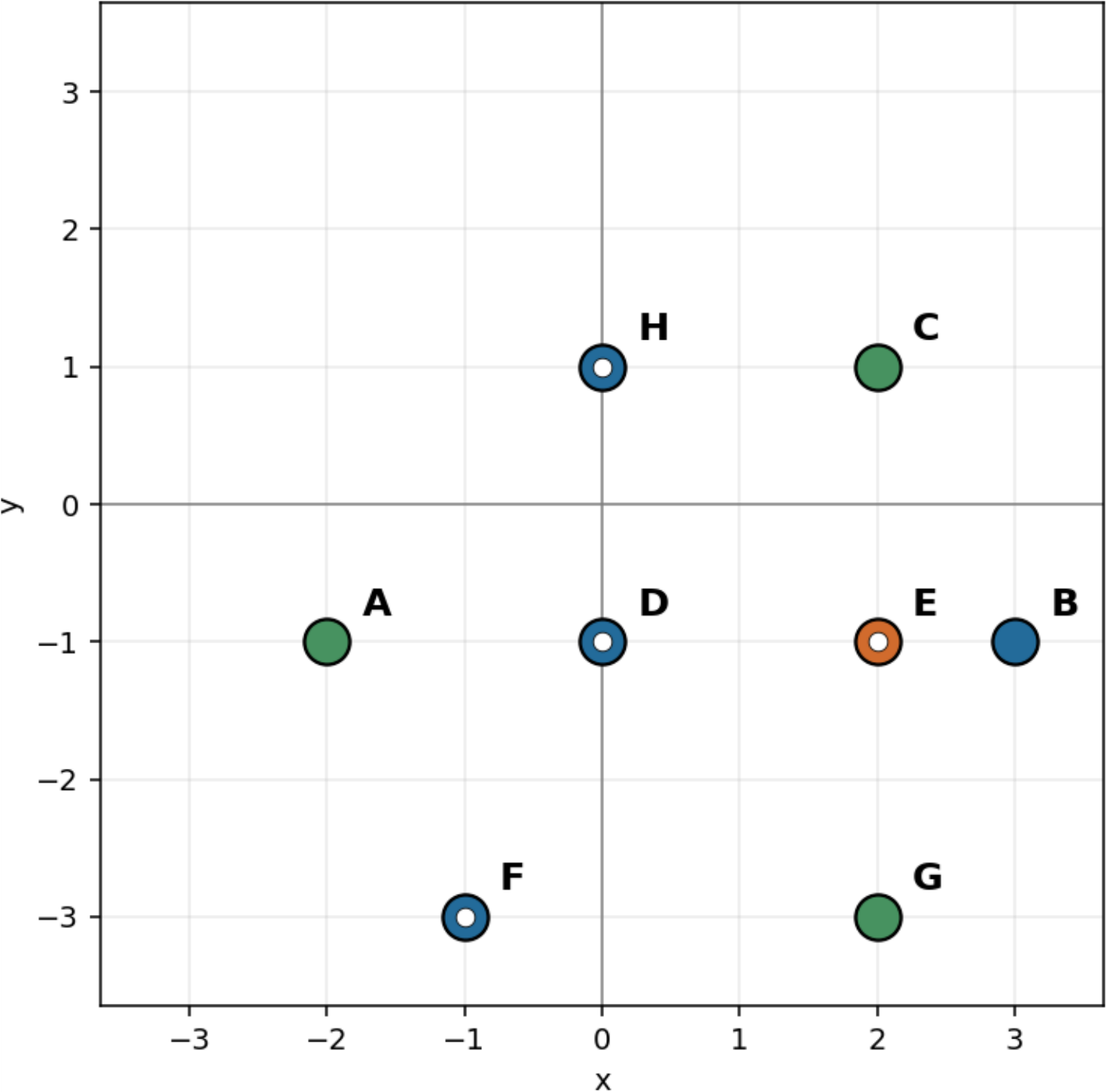}}{Hard}{Map F rotates a point 90$^\circ$ clockwise about the origin, then translates by (-1,1). Map G reflects a point in y=x, then translates by (1,-1). Count ordered pairs (P,Q) of DISTINCT labeled points such that F(P)=G(Q), their original colors differ, AND exactly one of P and Q has a white dot. How many ordered pairs qualify?}{2}}
\caption{Examples from the fixed validation probe.}
\label{fig:validation-probe-cases}
\end{figure*}

\noindent\textbf{Validation probes.}
Figure~\ref{fig:validation-probe-cases} presents some representative examples from the fixed validation probe $D_V$ across the four visual topics and three difficulty levels. Within each topic, the questions progress from single-step visual queries to multi-step reasoning under complex constraints.

\begin{figure*}[!p]
\raggedright
\newlength{\casepanelwidth}
\newlength{\caseimagewidth}
\newsavebox{\caseimgbox}
\newsavebox{\casetextbox}
\setlength{\casepanelwidth}{\dimexpr(\textwidth-\columnsep)/2\relax}
\setlength{\caseimagewidth}{.30\casepanelwidth}
\newcommand{\CaseLiteral}[1]{\detokenize{#1}}
\newcommand{\CaseBreak}{\hfil\break\vadjust{\vskip 1.5pt}}
\newcommand{\SyntheticCase}[6]{%
  \begin{minipage}[t]{\casepanelwidth}
  \vspace{0pt}%
  \sbox{\caseimgbox}{#1}%
  \setbox\casetextbox=\vbox{%
    \hsize=\casepanelwidth
    \raggedright
    \fontsize{6.6}{7.4}\selectfont
    \hangindent=\dimexpr\wd\caseimgbox+6pt\relax
    \hangafter=-\numexpr(\number\ht\caseimgbox+\number\baselineskip-1)/\number\baselineskip+1\relax
    \noindent
    \llap{\smash{\raisebox{\dimexpr-\ht\caseimgbox+\ht\strutbox\relax}{\usebox{\caseimgbox}}}\hspace{6pt}}%
    {\fontfamily{cmtt}\selectfont
      {\normalfont\bfseries Proposer: }\CaseLiteral{<plan>}#2\CaseLiteral{</plan>}\CaseBreak
      \CaseLiteral{<question>}#3\CaseLiteral{</question>}
      \CaseLiteral{<answer>}#4\CaseLiteral{</answer>}}\CaseBreak
    {\fontsize{7.2}{10}\selectfont\color{#6}\textbf{Vote answer:} #5}%
  }%
  \usebox{\casetextbox}%
  \ifdim\ht\casetextbox<\ht\caseimgbox
    \vspace*{\dimexpr\ht\caseimgbox-\ht\casetextbox\relax}%
  \fi
  \end{minipage}%
}
\newcommand{\SyntheticCaseRow}[3]{%
  {\fontsize{9}{12}\selectfont\noindent\textbf{#1}\par}\vspace{2pt}%
  \noindent#2\hfill#3\par\vspace{6pt}%
}
\definecolor{syntheticVoteCorrect}{HTML}{1B6538}
\definecolor{syntheticVoteWrong}{HTML}{B00020}

\SyntheticCaseRow{Tabular}{%
  \SyntheticCase{\includegraphics[width=\caseimagewidth,height=80pt,keepaspectratio]{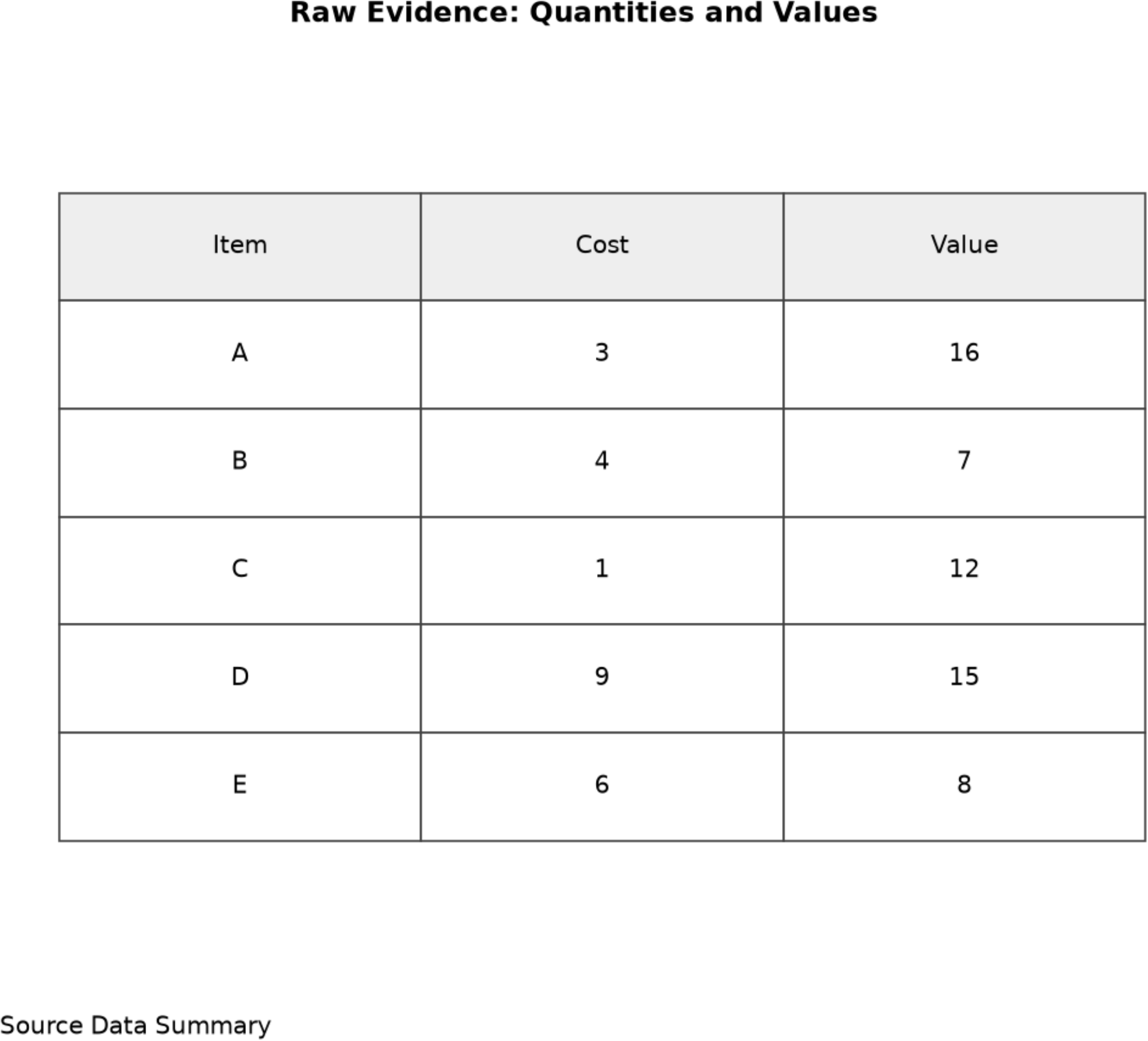}}{\CaseLiteral{Show the raw evidence table [['Item', 'Cost', 'Value'], ['A', 3, 16], ['B', 4, 7], ['C', 1, 12], ['D', 9, 15], ['E', 6, 8]]. Use a clear header row, aligned numerical columns and a compact title describing the quantities; no derived results. Show full marginalia and identifying labels only. Omit the question, solution, answer, task predicates and construction-only formulas.}}{\CaseLiteral{Choose exactly 2 items with combined cost at most 11. What is the largest total value obtained by discarding one chosen item after purchase?}}{\CaseLiteral{17}}{16 (7/10)}{syntheticVoteCorrect}%
}{%
  \SyntheticCase{\includegraphics[width=\caseimagewidth,height=80pt,keepaspectratio]{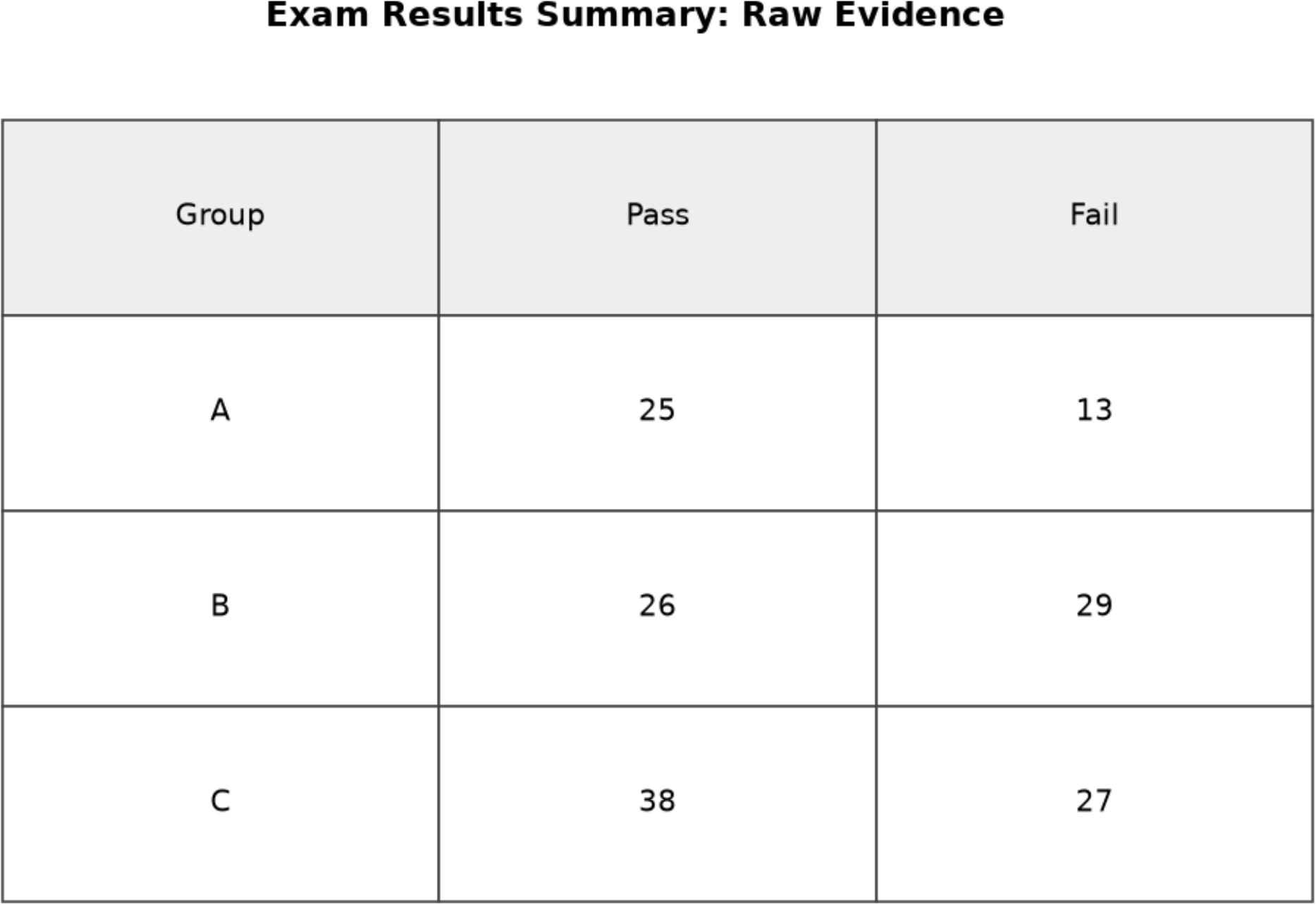}}{\CaseLiteral{Draw a readable table with headers ['Group', 'Pass', 'Fail'] and exact rows [['A', 25, 13], ['B', 26, 29], ['C', 38, 27]]. Give clear row labels, aligned numerical columns and a compact title describing the quantities; no derived results. Show raw evidence and identifying labels only. Omit the question, solution, answer, task predicates and construction-only formulas.}}{\CaseLiteral{Only admitted students from group B take an exam. Among those who fail, how many are from group C?}}{\CaseLiteral{27}}{0 (6/10)}{syntheticVoteCorrect}%
}

\SyntheticCaseRow{Statistical chart}{%
  \SyntheticCase{\includegraphics[width=\caseimagewidth,height=80pt,keepaspectratio]{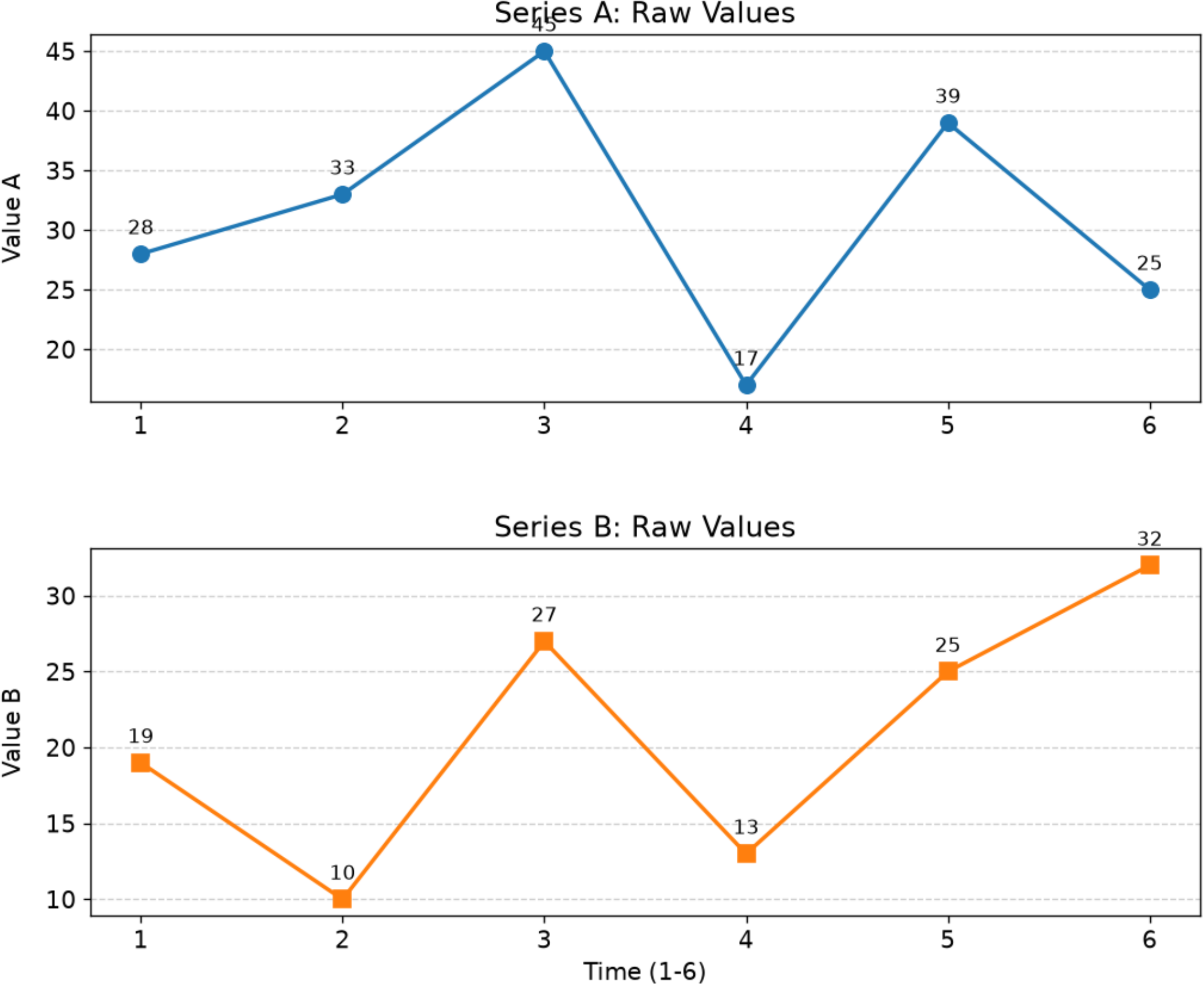}}{\CaseLiteral{Draw two aligned time-series panels with times 1 through 6. Top series A has values [28, 33, 45, 17, 39, 25]; bottom series B has values [19, 10, 27, 13, 25, 32]. Mark exact values at each point and use the same time scale with independently labeled axes. No derived differences or totals. Show raw evidence and identifying labels only. Omit the question, solution, answer, task predicates and construction-only formulas.}}{\CaseLiteral{What is the first time when A exceeds B by at least 24?}}{\CaseLiteral{3}}{none (7/10)}{syntheticVoteCorrect}%
}{%
  \SyntheticCase{\includegraphics[width=\caseimagewidth,height=80pt,keepaspectratio]{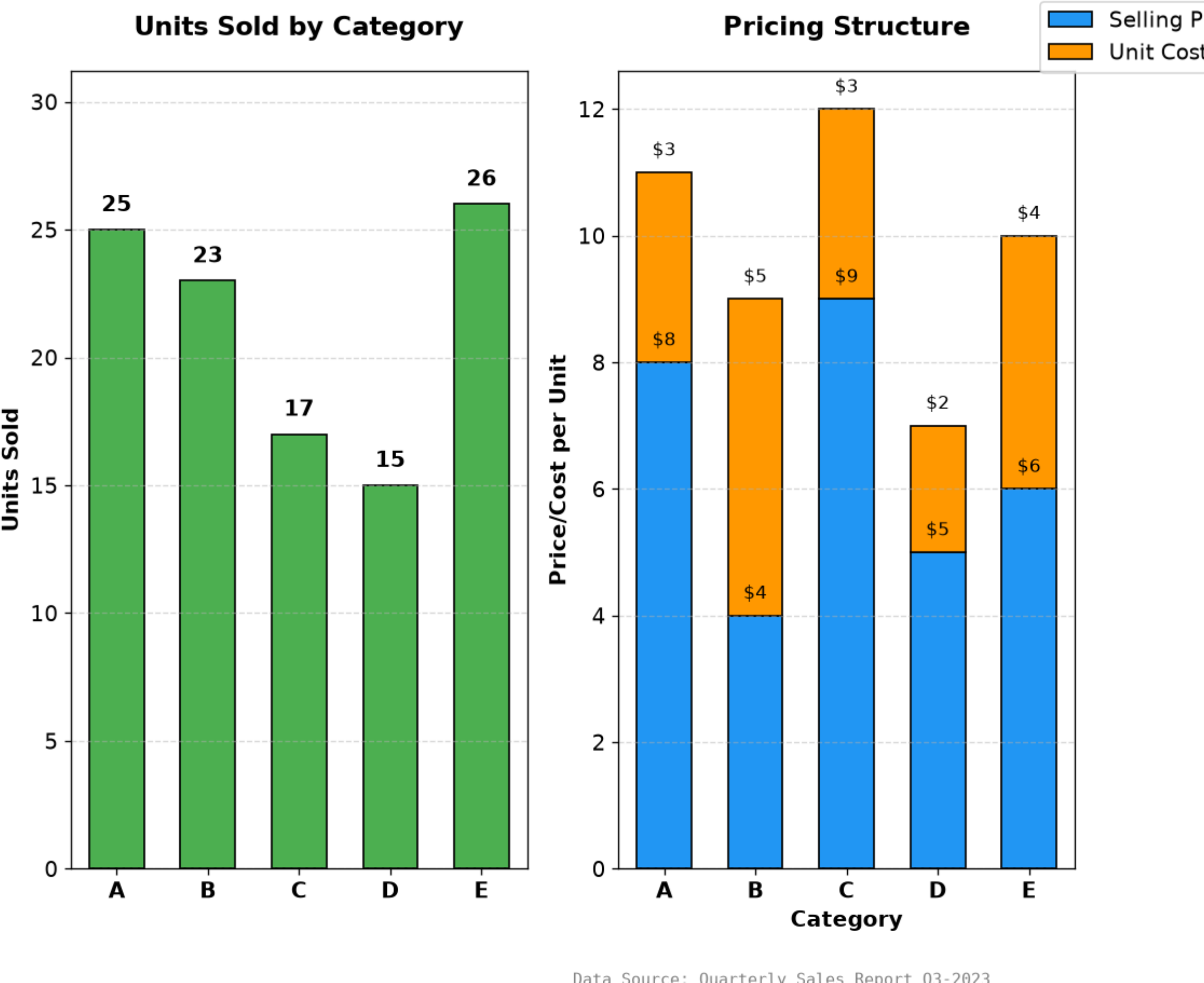}}{\CaseLiteral{Draw two aligned panels with categories A,B,C,D,E in the same order. Left: bars for units sold [25, 23, 17, 15, 26], annotate each bar. Right: paired bars for unit selling price [8, 4, 9, 5, 6] and unit cost [3, 5, 3, 2, 4], annotate each and include a legend. Use independent labeled linear axes, clear margins, and a compact source caption. Omit the question, solution, answer, task predicates and construction-only formulas.}}{\CaseLiteral{What is total revenue from category B?}}{\CaseLiteral{92}}{92 (8/10)}{syntheticVoteCorrect}%
}

\SyntheticCaseRow{Function plot}{%
  \SyntheticCase{\includegraphics[width=\caseimagewidth,height=80pt,keepaspectratio]{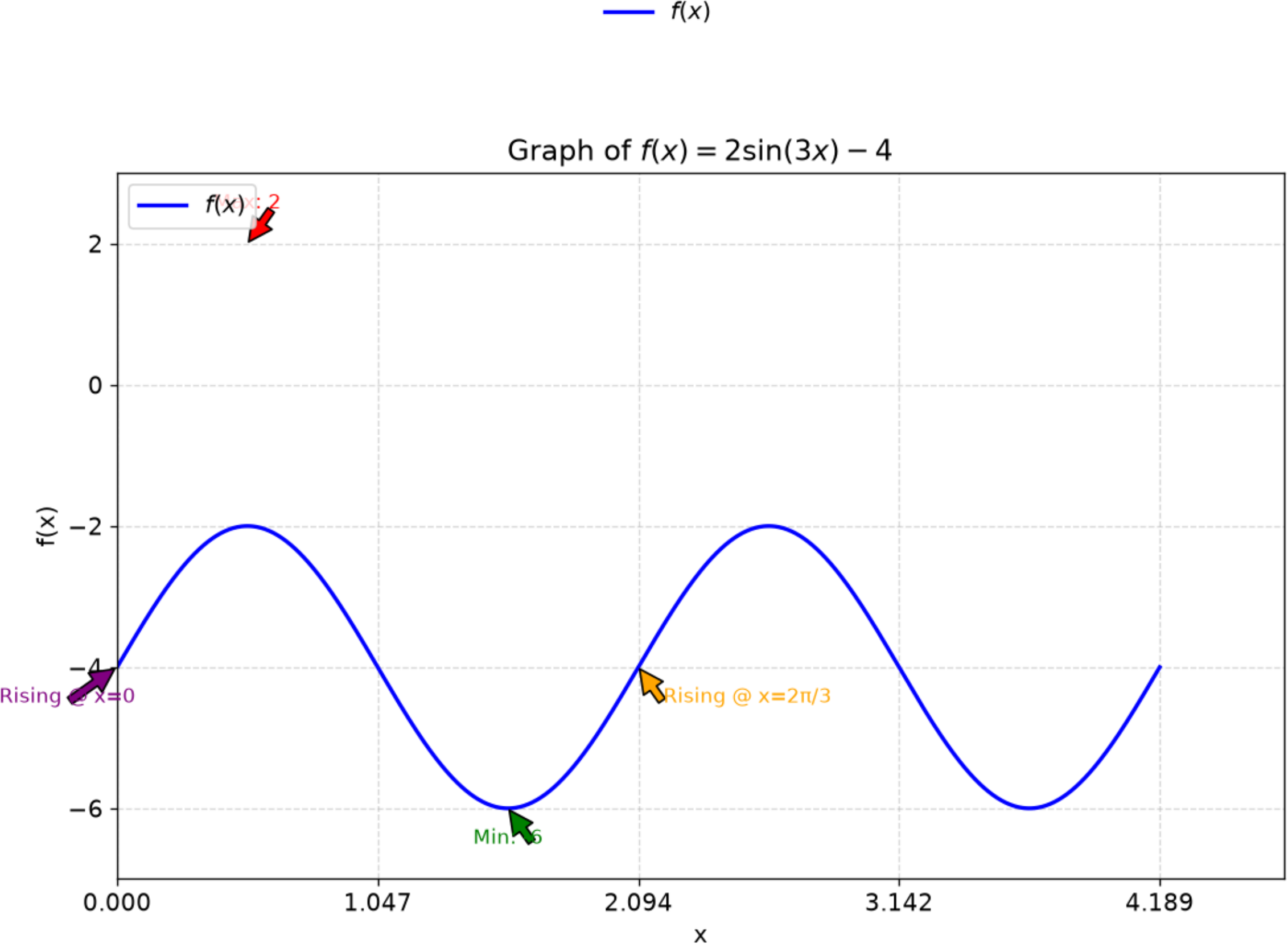}}{\CaseLiteral{Draw f(x)=2*sin(3*x)+(-4) over two full periods, using the expression only for construction. Label the maximum 2, minimum -6, a rising midline crossing at x=0 and the next rising midline crossing at x=2/3*pi. Hide the formula and frequency; use pi-based ticks and a compact frequency legend. Show raw evidence and identifying labels only. Omit the question, solution, answer, task predicates and construction-only formulas.}}{\CaseLiteral{For all real x, f(x)=A*sin(w*x)+C with A,w>0. What is the smallest positive period T?}}{\CaseLiteral{2*pi/3}}{$2\pi/3$ (8/10)}{syntheticVoteCorrect}%
}{%
  \SyntheticCase{\includegraphics[width=\caseimagewidth,height=80pt,keepaspectratio]{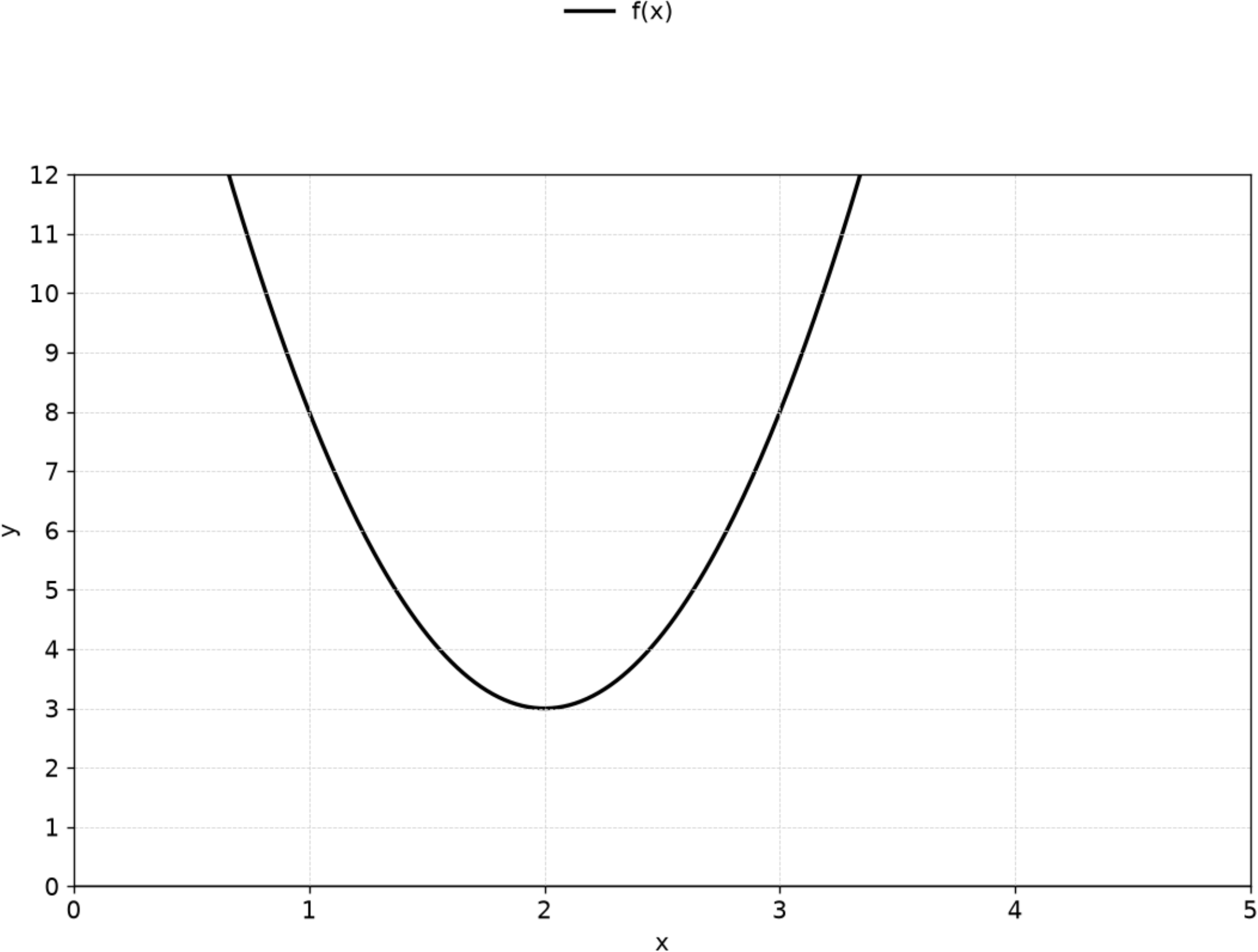}}{\CaseLiteral{Draw f(x)=5*(x-(2))^2+(3) as a smooth parabola without printing the formula. Label the vertex (2,3) and points ((1,8),}\allowbreak\CaseLiteral{(3,8)). Show both arms, integer-coordinate axes and ample margins. Do not draw derived solution quantities. Show raw evidence and identifying labels only. Omit the question, solution, answer, task predicates and construction-only formulas.}}{\CaseLiteral{For every real x, f(x)=A*(x-h)^2+k. What is A?}}{\CaseLiteral{5}}{5 (7/10)}{syntheticVoteCorrect}%
}

\SyntheticCaseRow{Perception \& puzzles}{%
  \SyntheticCase{\includegraphics[width=\caseimagewidth,height=80pt,keepaspectratio]{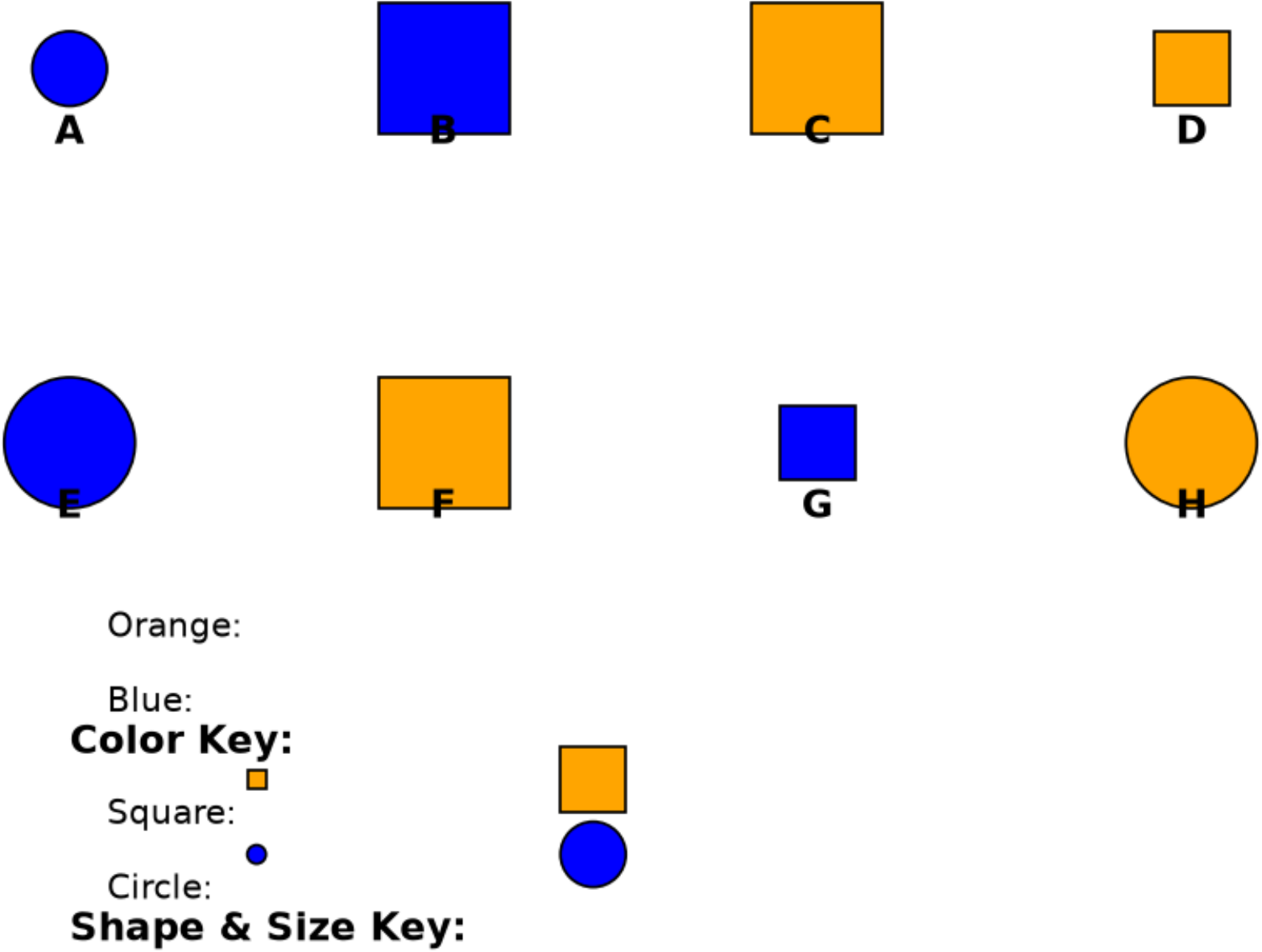}}{\CaseLiteral{Draw two separated rows of four objects with labels A through H. Attributes per object are [{'label': 'A', 'shape': 'circle', 'color': 'blue', 'size': 'small'}, {'label': 'B', 'shape': 'square', 'color': 'blue', 'size': 'large'}, {'label': 'C', 'shape': 'square', 'color': 'orange', 'size': 'large'}, {'label': 'D', 'shape': 'square', 'color': 'orange', 'size': 'small'}, {'label': 'E', 'shape': 'circle', 'color': 'blue', 'size': 'large'}, {'label': 'F', 'shape': 'square', 'color': 'orange', 'size': 'large'}, {'label': 'G', 'shape': 'square', 'color': 'blue', 'size': 'small'}, {'label': 'H', 'shape': 'circle', 'color': 'orange', 'size': 'large'}]. Give equal padding, a size legend, and clear color/shape labels.}}{\CaseLiteral{How many distinct subsets of exactly 3 objects have at least 2 blue items, at most 1 large item and at most 1 square? Count each valid subset once, regardless of order.}}{\CaseLiteral{3}}{3 (5/10)}{syntheticVoteCorrect}%
}{%
  \SyntheticCase{\includegraphics[width=\caseimagewidth,height=80pt,keepaspectratio]{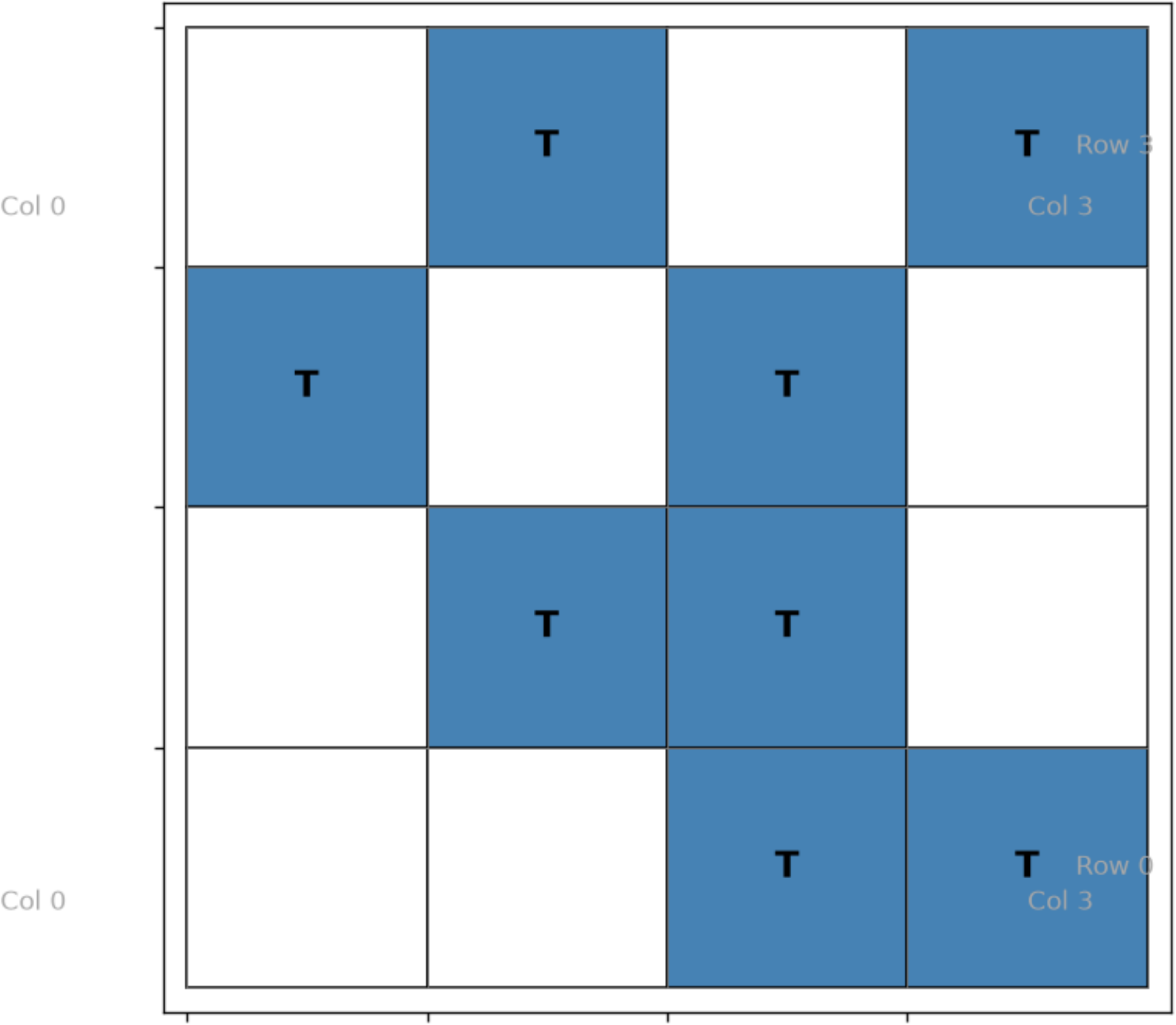}}{\CaseLiteral{Draw a 4 by 4 equal-cell grid. Shade exactly the cells [(0,2),}\allowbreak\CaseLiteral{(0,3),}\allowbreak\CaseLiteral{(1,1),}\allowbreak\CaseLiteral{(1,2),}\allowbreak\CaseLiteral{(2,0),}\allowbreak\CaseLiteral{(2,2),}\allowbreak\CaseLiteral{(3,1),}\allowbreak\CaseLiteral{(3,3)] blue; every other cell is outside the target. Row indices increase downward, column indices increase rightward. Mark row 0 on the top, row 3 on the bottom, and column 0 on the left. Give small numeric margins and a clear caption describing the selected cells only. No derived counts or task instructions. Show raw evidence and identifying labels only. Omit the question, solution, answer, task predicates and construction-only formulas.}}{\CaseLiteral{What is the minimum number of L trominoes needed to tile only the blue region? Each piece covers three edge-adjacent blue cells, pieces may translate but not rotate, and no blue cell is covered twice.}}{\CaseLiteral{5}}{3 (5/10)}{syntheticVoteWrong}%
}

\caption{Examples of synthetic data.
Green and red indicate correct and incorrect Solver vote labels, respectively.}
\label{fig:synthetic-data-cases}
\end{figure*}

\noindent\textbf{Synthetic data.}
Figure~\ref{fig:synthetic-data-cases} shows synthesized examples from \method{}. The proposer's plans specify raw visual evidence without leaking answers into the image. On these examples, the solver's majority-vote labels are more reliable than the proposer's auxiliary answers, correcting three of eight cases. However, voting can still fail on unsolvable tasks, such as the bottom-right L-tromino example where an $8$-cell blue region cannot be tiled by $3$-cell pieces.
\vspace{-4pt}

\end{document}